\documentclass{article}
\usepackage[OT1]{fontenc}
\usepackage{arxiv_preprint,times}
\usepackage{amsmath,amsfonts,bm}

\def\eqref#1{equation~\ref{#1}}
\def\1{\bm{1}}

\DeclareMathAlphabet{\mathsfit}{\encodingdefault}{\sfdefault}{m}{sl}
\SetMathAlphabet{\mathsfit}{bold}{\encodingdefault}{\sfdefault}{bx}{n}

\usepackage[hyphens]{url}
\usepackage{graphicx}
\usepackage{float}
\usepackage{wrapfig}
\usepackage[section]{placeins}
\usepackage{array}
\usepackage{hyperref}
\hypersetup{hidelinks}

\usepackage{natbib}
\usepackage{caption}
\usepackage{algorithm}
\usepackage{algorithmic}
\usepackage{amsmath,amssymb}
\usepackage{booktabs}
\usepackage[percent]{overpic}
\usepackage{multirow}
\usepackage[table]{xcolor}
\usepackage[most]{tcolorbox}
\usepackage{listings}

\usepackage{newfloat}
\DeclareCaptionStyle{ruled}{labelfont=normalfont,labelsep=colon,strut=off}
\lstdefinestyle{seedpython}{
    language=Python,
    basicstyle=\ttfamily\footnotesize,
    frame=single,
    rulecolor=\color{black!35},
    backgroundcolor=\color{black!2},
    columns=fullflexible,
    keepspaces=true,
    showstringspaces=false,
    breaklines=true,
    tabsize=4,
    xleftmargin=2pt,
    xrightmargin=2pt,
    aboveskip=6pt,
    belowskip=8pt,
    numbers=none,
}
\floatstyle{ruled}
\newfloat{listing}{tb}{lst}{}
\floatname{listing}{Listing}
\title{Evolutionary-Potential-Aware Iterative Preference Learning for LLM-Based Automatic Heuristic Design}
\author{
Jiawei Xu\textsuperscript{1}, Zhuo-Yong Huang\textsuperscript{2}, Feng-Feng Wei\textsuperscript{2,}\thanks{Corresponding author.}\hspace{0.5em}, Wei-Neng Chen\textsuperscript{2}\\[0.1cm]
\textsuperscript{1}School of Software Engineering, South China University of Technology\\
\textsuperscript{2}School of Computer Science and Engineering, South China University of Technology\\[0.1cm]
\texttt{1093178468david@gmail.com, huangzhuoyong2022@163.com}\\
\texttt{fengfeng\_scut@163.com, cschenwn@scut.edu.cn}
}

\DeclareMathSizes{7.7}{7.7}{5.4}{5}
\begin{document}

\maketitle

\begin{abstract}
Automatic Heuristic Design (AHD) uses large language models (LLMs) to construct heuristics for complex optimization problems. Existing LLM adaptation methods largely learn from the immediate performance of generated heuristics, overlooking the longer-term evolutionary potential revealed by their descendants. Search trees naturally preserve parent--descendant relationships and the outcomes of subsequent exploration, providing preference supervision. We propose an evolutionary-potential-aware iterative preference learning framework for LLM-based AHD that converts this information into search-feedback signals. After each MCTS expansion, newly observed descendants {update} the {Evolutionary Potential Score (EPS)} of their ancestors; pairwise order reversals in local rankings then yield search-feedback preference pairs. These pairs encode future search value and complement adjacent on-policy preferences for the immediate quality of newly generated candidates. We use both signals to fine-tune a local LLM through direct preference optimization. The updated LLM subsequently guides MCTS exploration, closing the iterative search--learning loop. With shared operator weights and a quantized 7B model, MCTS-EPPL achieves the best LLM-based AHD result in eight of nine ACO task--scale settings and converges rapidly across all four tasks. Code is available at \url{https://github.com/xu-0502/MCTS-EPPL}.

\end{abstract}

\section{Introduction}

Complex optimization problems arise widely in logistics~{\citep{tresca2022automating}}, scheduling~{\citep{palacio2022qlearning}}, multimodal transportation~{\citep{pereira2021r5r}}, and robotics~{\citep{tan2021coverage}}. Their computational complexity and heterogeneous constraints often make practical solutions dependent on carefully designed heuristics, whose development requires substantial domain expertise and repeated trial and error. Automatic Heuristic Design (AHD) seeks to automate this process. Although genetic-programming-based approaches and hyper-heuristics have achieved notable progress~{\citep{burke2009exploring,burke2013hyper}}, their search spaces remain constrained by human-defined primitives and operators. Recent advances in code-capable Large Language Models (LLMs)~{\citep{chen2021evaluating}} offer a new opportunity to explore more open-ended heuristic spaces with less manual specification.

Existing LLM-based AHD methods either improve fixed-model search through evolution, reflection, heuristic-set search, or MCTS~{\citep{liu2024eoh,ye2024reevo,liu2026eohs,zheng2025mctsahd}}, or adapt local models using reinforcement learning and performance-ranked preferences~{\citep{surina2025evotune,huang2025calm,liu2025finetuning}}. Related systems such as FunSearch and AlphaEvolve combine LLM generation with evolutionary search and executable evaluation~{\citep{romeraparedes2024funsearch,novikov2025alphaevolve}}. Yet model-adaptation methods largely learn from immediate performance or ranking, leaving descendant evidence in an MCTS tree underused. A complete discussion of these directions is provided in Appendix~\ref{app:related_work}.

Immediate performance is an incomplete measure of a heuristic's search value: a modest parent may yield strong descendants, whereas a competitive parent may not. An AHD tree naturally records these parent--descendant relationships, so later expansions can retrospectively revise how promising earlier heuristics appear. MCTS-DPO~{\citep{xie2024mctsdpo}} and SVPO~{\citep{chen2024svpo}} show that tree-search outcomes can provide model-learning signals. {The Evolutionary Potential Score (EPS)} summarizes observed descendant evidence as a proxy for search potential. {While Clade-AHD~\citep{lai2026cladeahd} uses descendant evidence to guide search selection, MCTS-EPPL uses it to construct preference pairs for updating the generator. CALM~\citep{huang2025calm} and EvoTune~\citep{surina2025evotune} also adapt a model during heuristic search. MCTS-EPPL combines immediate-performance preferences with descendant-induced EPS ranking reversals for DPO.}

Building on this observation, we propose \textbf{M}onte \textbf{C}arlo \textbf{T}ree \textbf{S}earch-Guided \textbf{E}volutionary-\textbf{P}otential-Aware Iterative \textbf{P}reference \textbf{L}earning (\textbf{MCTS-EPPL}), an iterative search--learning framework built upon MCTS-AHD. Adjacent on-policy preferences capture the immediate quality of newly generated candidates, whereas search-feedback preferences capture an ancestor's future search value through descendant-induced reversals in pairwise EPS order. These complementary signals fine-tune a local LLM through DPO, after which the updated model continues MCTS exploration. Experiments on multiple NP-hard combinatorial optimization tasks show that MCTS-EPPL outperforms comparable local-model baselines and representative AHD methods powered by stronger commercial LLM APIs.

Our main contributions are summarized as follows:
(1) we propose MCTS-EPPL, which integrates Monte Carlo tree search with continual preference optimization of a locally trainable LLM;
(2) we design a preference-oriented expansion strategy that, under a fixed
evaluation budget, generates multiple comparable candidates under shared operator contexts;
(3) we introduce EPS and an evolutionary-potential-aware preference mechanism that converts subtree-induced pairwise ranking reversals into search-feedback preferences while jointly exploiting adjacent on-policy performance preferences.

\section{Preliminaries}
\label{sec:preliminaries}

\subsection{Monte Carlo Tree Search for Automatic Heuristic Design}
\label{subsec:mcts_preliminaries}

Monte Carlo Tree Search (MCTS) incrementally constructs a search tree by
balancing the exploitation of promising nodes and the exploration of
insufficiently visited ones. In MCTS-AHD~{\citep{zheng2025mctsahd}}, the
root $n_r$ is a virtual node, while each non-root node $n$ stores an
executable heuristic $h_n\in\mathcal{H}$, its linguistic description, a
quality value $Q(n)$, and a visit count $N(n)$.
The tree is initialized using actions $i1$ and $e1$, and then repeatedly
performs selection, expansion, simulation, and backpropagation until the
evaluation budget $T$ is exhausted.

\par\smallskip
\noindent\textit{LLM-based Actions:}
MCTS-AHD employs six prompt-based actions, each containing the task
description, predefined algorithmic framework, and key-function
specifications; actions other than $i1$ additionally use existing
heuristics and their descriptions.
Action $i1$ initializes a heuristic; $e1$ combines heuristics from
different root subtrees; and $e2$ improves a parent using an elite
reference. Action $m1$ modifies mechanisms or structure, whereas $m2$
refines parameters. Action $s1$ integrates useful designs along the
selected root path. Complete prompts are provided in
Appendix~\ref{app:mcts_action_prompts}.

\par\smallskip
\noindent\textit{Selection:}
Starting from the root, MCTS-AHD recursively selects the child with the
largest Upper Confidence Bound for Trees (UCT) value:
\begin{equation}
\operatorname{UCT}(c)
=
\frac{Q(c)-q_{\min}}{q_{\max}-q_{\min}}
+
\lambda_t
\sqrt{
\frac{\ln\!\left(N(n)+1\right)}
     {N(c)}
},
\label{eq:mcts_uct}
\end{equation}
where $c\in\operatorname{Children}(n)$, and $q_{\max}$ and $q_{\min}$
are the maximum and minimum quality values observed during search. The
first term favors high-quality nodes, while the second encourages the
exploration of less frequently visited nodes. The exploration factor
decays linearly as
\begin{equation}
\lambda_t
=
\lambda_0\frac{T-t}{T},
\label{eq:exploration_decay}
\end{equation}
where $t$ is the number of completed heuristic evaluations and
$\lambda_0$ is the initial exploration factor.

\par\smallskip
\noindent\textit{Progressive Widening:}
MCTS-AHD allows previously expanded nodes to acquire additional children
through progressive widening. A node $n$ can be expanded again when
\begin{equation}
\left\lfloor N(n)^{\alpha}\right\rfloor
\geq
\left|\operatorname{Children}(n)\right|,
\label{eq:progressive_widening}
\end{equation}
where $\alpha$ controls how the branching factor grows with the visit
count. When this condition is satisfied, $e1$ is applied to the virtual
root and $e2$ is applied to a non-root node.

\par\smallskip
\noindent\textit{Expansion:}
For regular expansion, MCTS-AHD applies $e2$, $m1$, $m2$, and $s1$ to
the selected leaf node. If each mutation action generates $k$ candidates
and $e2$ and $s1$ each generate one candidate, the expansion produces
$2k+2$ new heuristics.

\par\smallskip
\noindent\textit{Simulation:}
Instead of performing stochastic rollouts, MCTS-AHD directly executes
each generated heuristic $h$ on a task-specific evaluation dataset
$\mathcal{D}$. Its evaluated performance $g(h)$ is assigned to the
corresponding leaf node $n_{\ell}$:
\begin{equation}
Q(n_{\ell})\leftarrow g(h),
\qquad
N(n_{\ell})\leftarrow 1.
\label{eq:leaf_evaluation}
\end{equation}
The evaluation results are also used to update the global quality bounds
and the elite heuristic set.

\par\smallskip
\noindent\textit{Backpropagation:}
After leaf evaluation, quality and visit statistics are propagated toward
the root. For each node $n$ on the selected ancestor path,
\begin{equation}
Q(n)\leftarrow\max_{c\in\operatorname{Children}(n)}Q(c),
\qquad
N(n)\leftarrow\sum_{c\in\operatorname{Children}(n)}N(c).
\label{eq:mcts_backup}
\end{equation}
Thus, an internal node records the best quality among its children and
the sum of their visit counts.

\newcommand{\FrameworkFigure}{%
\begin{figure}[t]
    \centering
    \includegraphics[width=\textwidth]{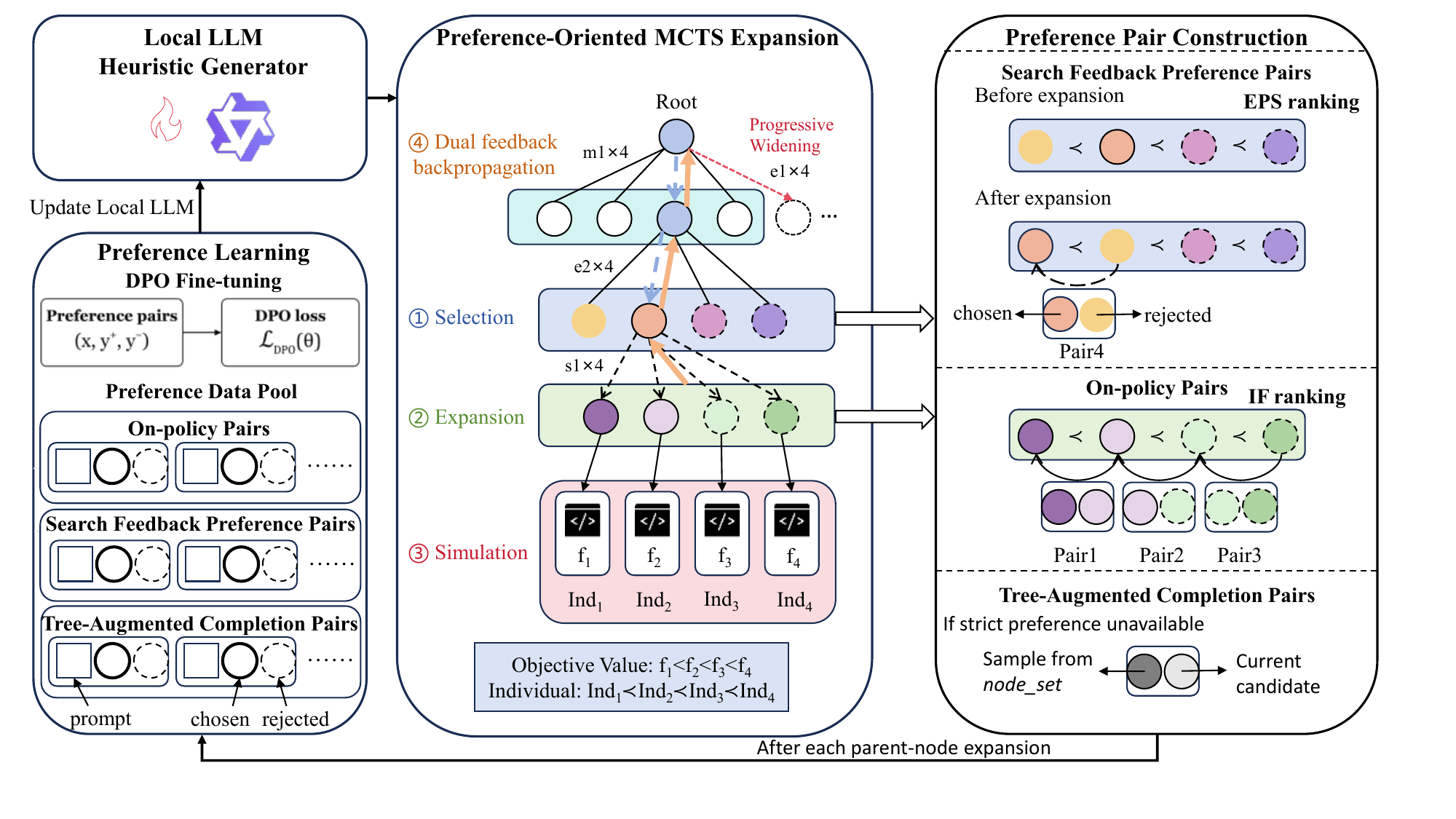}
    \caption{
    Overview of MCTS-EPPL. The local LLM generates multiple heuristic
    candidates during MCTS expansion. Adjacent candidates in the immediate-fitness
    ranking form on-policy preference pairs, while descendant-induced
    reversals in pairwise EPS order are converted into search-feedback preference
    pairs. Both types of preferences are used for DPO fine-tuning, after
    which the updated model continues MCTS search on the existing tree. The illustrated rankings follow the minimization convention.
    }
    \label{fig:framework}
\end{figure}%
}

\subsection{Direct Preference Optimization}
\label{subsec:dpo_preliminaries}

Direct Preference Optimization (DPO) optimizes a language model directly
from preference pairs without training a separate reward
model~{\citep{rafailov2023direct}}. In algorithm discovery, evaluation
results collected during search can be converted into preference
supervision, as adopted by EvoTune~{\citep{surina2025evotune}} and
Fine-tuning Large Language Model for Automated Algorithm
Design~{\citep{liu2025finetuning}}. Let $\pi_{\theta}(y\mid x)$ denote the
trainable policy and $\pi_{\mathrm{ref}}(y\mid x)$ a fixed reference
policy initialized from the base model.

A preference dataset is represented as
\begin{equation}
\mathcal{D}_{\mathrm{pref}}
=
\left\{
\left(x_i,y_i^{+},y_i^{-}\right)
\right\}_{i=1}^{M},
\label{eq:preference_dataset}
\end{equation}
where $y_i^{+}$ and $y_i^{-}$ are respectively the preferred and
rejected algorithms under the same prompt $x_i$. In automated algorithm
design, their ordering is typically determined by evaluated program
performance.

Given preference pairs, the model is optimized using the standard DPO
loss:
{\footnotesize
\begin{equation}
\mathcal{L}_{\mathrm{DPO}}(\theta)
=-
\mathbb{E}_{(x,y^{+},y^{-})\sim\mathcal{D}_{\mathrm{pref}}}
\!\left[
\log\sigma\!\left(
\beta\!\left[
\log\frac{\pi_{\theta}(y^{+}\mid x)}
{\pi_{\mathrm{ref}}(y^{+}\mid x)}
-\log\frac{\pi_{\theta}(y^{-}\mid x)}
{\pi_{\mathrm{ref}}(y^{-}\mid x)}
\right]\right)\right].
\label{eq:dpo_loss}
\end{equation}
}
Here, $\sigma(\cdot)$ is the sigmoid function. Minimizing this loss
increases the relative likelihood of the preferred algorithm while
regularizing the policy with respect to the reference model.

\section{Methodology}
\label{sec:methodology}

\subsection{Overview}
\label{subsec:overview}

We propose MCTS-EPPL, an iterative framework that couples MCTS-based
heuristic search with continual preference optimization of a local LLM.
Each expansion yields two complementary learning signals: comparisons
among co-generated candidates identify immediate quality, while descendant
evidence retrospectively assesses future search value. MCTS statistics
separately direct subsequent node selection.
Following MCTS-AHD~{\citep{zheng2025mctsahd}}, the root is a virtual node,
while each non-root node $v$ stores a complete heuristic $h_v$, together
with its linguistic description or thought, executable implementation,
direction-normalized immediate objective value $f(h_v)$, MCTS quality
value $Q(v)$, and visit count $N(v)$. We further associate each node
with an Evolutionary Potential Score (EPS) that characterizes its
potential according to the outcomes of its generated descendants.
The objective $f$ is unchanged for minimization tasks and negated for
maximization tasks, so smaller values consistently indicate better
performance, whereas $Q(v)$ is a separate node-level MCTS utility used
for selection and backpropagation, with larger values indicating more
promising nodes.

As illustrated in Figure~\ref{fig:framework}, MCTS selects a node for
expansion, after which the local LLM generates multiple candidate
heuristics under a shared operator context. Candidate evaluation updates
MCTS statistics for subsequent node selection and updates the EPS values
of affected ancestors. Comparisons of adjacent candidates in the
immediate-objective ranking produce on-policy preferences for immediate
quality, whereas reversals in pairwise EPS order produce search-feedback
preferences for future search value and DPO fine-tuning.

\FrameworkFigure

\subsection{Preference-Oriented MCTS Expansion}
\label{subsec:preference_expansion}

MCTS-EPPL retains the node-selection and progressive-widening mechanisms
of MCTS-AHD~{\citep{zheng2025mctsahd}}, but modifies the expansion stage to
produce multiple comparable candidates under the same input context. This
controlled context makes preference comparisons attributable to generated
heuristics rather than to prompt variation.
For a parent node selected through regular MCTS selection, only one
operator is applied per expansion. Let
\begin{equation}
\mathcal{O}=\{e2,m1,m2,s1\}
\end{equation}
be the operator set, and let $w_o$ denote the weight of operator
$o\in\mathcal{O}$. Its sampling probability, which controls the
frequency of each evolutionary direction, is
\begin{equation}
P(o)
=
\frac{w_o}
{\sum_{o'\in\mathcal{O}}w_{o'}}.
\label{eq:operator_probability}
\end{equation}

After selecting an operator, the current policy independently samples
$n$ candidate heuristics using the same parent, operator, and input
prompt; for $e2$, all candidates in the same expansion additionally
share the same reference heuristic. All candidates are evaluated, and
at most the $k_{\mathrm{save}}$ valid candidates with the smallest
$f(h)$ values are inserted into the MCTS tree, where
\begin{equation}
1\leq k_{\mathrm{save}}\leq n.
\label{eq:save_k_range}
\end{equation}
Other valid candidates do not participate in subsequent MCTS selection,
but their generation and evaluation records remain available for EPS
computation and preference construction.

When progressive widening is triggered, the operator logic follows
MCTS-AHD: $e1$ is applied to the virtual root, whereas $e2$ is applied
to a non-root node. The current policy likewise samples $n$ candidate
heuristics under the same input context, but only the valid candidate
with the smallest $f(h)$ is retained, preserving the one-child widening
behavior of MCTS-AHD. The remaining valid candidates are
still used for EPS computation and preference construction. After
evaluation, dual-feedback backpropagation updates the MCTS statistics
$Q$ and $N$ along the ancestor path and recomputes the EPS values of
affected nodes.

\subsection{Evolutionary Potential Score}
\label{subsec:eps}

The immediate objective value $f(h)$ measures only the current quality
of a heuristic and may not reflect its ability to generate strong
descendants. We therefore define EPS by aggregating descendant
performance across different generation depths. Let $\mathcal{G}_t$
denote all valid candidate records $u$ generated up to search step $t$,
including those not retained by the top-$k_{\mathrm{save}}$ rule, where
$h_u$ denotes the heuristic stored in record $u$. We exclude a candidate
from EPS computation if $f(h_u)$ is identical to that of its parent
heuristic or, when generated by $e2$, identical to that of the reference
heuristic.

For a node $v$, its remaining descendant records at depth $\ell$ are
\begin{equation}
\mathcal{D}_{\ell}^{t}(v)
=
\left\{
u\in\mathcal{G}_t
\;\middle|\;
\operatorname{dist}_{\mathrm{gen}}(v,u)=\ell
\right\},
\label{eq:descendant_set}
\end{equation}
where $\operatorname{dist}_{\mathrm{gen}}(v,u)$ is the distance defined
by the recorded generation relationships. EPS therefore considers all
eligible generated heuristics rather than only formal tree nodes.

The maximum observed descendant depth is
\begin{equation}
D_t(v)
=
\max
\left\{
\ell:
\mathcal{D}_{\ell}^{t}(v)\neq\varnothing
\right\}.
\label{eq:max_descendant_depth}
\end{equation}

At each depth, the best and average descendant objective values are
combined:
\begin{equation}
S_{\ell}^{t}(v)
=
\alpha_{\mathrm{EPS}}
\min_{u\in\mathcal{D}_{\ell}^{t}(v)}
f(h_u)
\;+
\left(1-\alpha_{\mathrm{EPS}}\right)
\frac{1}{|\mathcal{D}_{\ell}^{t}(v)|}
\sum_{u\in\mathcal{D}_{\ell}^{t}(v)}
f(h_u),
\label{eq:layer_evolution_score}
\end{equation}
where $\alpha_{\mathrm{EPS}}\in[0,1]$ balances the best and
average descendant objective values at each depth.

The EPS of node $v$ is defined as
{\small
\begin{equation}
\operatorname{EPS}_{t}(v)
=
\begin{cases}
\displaystyle
\frac{
\sum_{\ell=1}^{D_t(v)}
\beta_{\mathrm{EPS}}^{\,\ell-1}
S_{\ell}^{t}(v)
}{
\sum_{\ell=1}^{D_t(v)}
\beta_{\mathrm{EPS}}^{\,\ell-1}
},
&
D_t(v)\geq 1,
\\[1.2em]
f(h_v),
&
D_t(v)=0,
\end{cases}
\label{eq:eps}
\end{equation}
}
where $\beta_{\mathrm{EPS}}\in(0,1]$ discounts distant descendants,
following the depth-attenuated credit assignment used in
Clade-AHD~{\citep{lai2026cladeahd}}. Under the direction-normalized
objective convention, a smaller EPS indicates stronger evolutionary
potential; if no eligible descendant exists, EPS reduces to the immediate
objective value $f(h_v)$ of the heuristic stored at the node. A strong descendant can lower an initially weaker ancestor's EPS below
that of a comparable peer, reversing their local ranking. This reversal
signals that new descendant evidence has changed which heuristic we
prefer based on its estimated evolutionary potential.

{ Unlike $Q$, which backpropagates the best child quality for UCT node selection, EPS combines descendant evidence across generation depths. Even with $\alpha_{\mathrm{EPS}}=1$, it aggregates the best value at each depth rather than retaining only one best descendant. EPS ranking reversals produce preference pairs for DPO updates of the generator, linking tree feedback to model parameters.}

\newcommand{\ACOResultsTable}{%
\begin{table}[!t]
    \centering
    \scriptsize
    \setlength{\tabcolsep}{2.0pt}
    \renewcommand{\arraystretch}{0.96}
    \captionsetup{font=footnotesize,skip=3pt}
    \caption{
ACO-based heuristic performance on OP, CVRP, and MKP (mean of three runs).
Arrows indicate the better direction; gray marks the best LLM-based AHD
result and bold the best overall result in each column.
}
    \label{tab:aco_results}
    \begin{tabular*}{\textwidth}{@{\extracolsep{\fill}}l*{9}{c}}
        \toprule
        &
        \multicolumn{3}{c}{OP} &
        \multicolumn{3}{c}{CVRP} &
        \multicolumn{3}{c}{MKP}
        \\
        \cmidrule(lr){2-4}
        \cmidrule(lr){5-7}
        \cmidrule(lr){8-10}
        &
        $N=50$ &
        $N=100$ &
        $N=200$ &
        $N=50$ &
        $N=100$ &
        $N=200$ &
        $N=100$ &
        $N=200$ &
        $N=500$
        \\
        Methods
        & Obj.$\uparrow$
        & Obj.$\uparrow$
        & Obj.$\uparrow$
        & Obj.$\downarrow$
        & Obj.$\downarrow$
        & Obj.$\downarrow$
        & Obj.$\uparrow$
        & Obj.$\uparrow$
        & Obj.$\uparrow$
        \\
        \midrule
        ACO
        & 14.808
        & 29.100
        & 49.402
        & 11.422
        & 18.871
        & 34.855
        & 22.714
        & 40.681
        & 95.486
        \\
        DeepACO
        & 14.438
        & 29.490
        & 51.829
        & \textbf{8.899}
        & \textbf{14.884}
        & \textbf{26.973}
        & 23.086
        & 41.973
        & 101.067
        \\
        \midrule
        \multicolumn{10}{c}{
            \textit{LLM-based AHD: GPT-4o-mini}
        }
        \\
        \midrule
        EoH
        & 14.694
        & 29.921
        & 52.768
        & 9.478
        & 15.721
        & 28.026
        & 22.951
        & 42.097
        & 102.771
        \\
        ReEvo
        & 14.901
        & 30.481
        & 52.944
        & 9.682
        & 16.084
        & 28.593
        & 22.587
        & 41.287
        & 99.962
        \\
        MCTS-AHD
        & 14.436
        & 29.503
        & 53.064
        & 9.811
        & 15.703
        & 27.645
        & 22.907
        & 41.832
        & 102.684
        \\
        CALM
        & 14.944
        & 30.558
        & 52.821
        & 9.397
        & 15.648
        & 28.244
        & 23.012
        & 42.118
        & 102.743
        \\
        \midrule
        \multicolumn{10}{c}{
            \textit{LLM-based AHD: Qwen2.5-7B-Instruct-INT4}
        }
        \\
        \midrule
        EoH
        & 14.896
        & 30.478
        & 55.179
        & 9.224
        & 15.812
        & 28.351
        & \cellcolor{gray!20}\textbf{23.180}
        & 42.126
        & 102.887
        \\
        ReEvo
        & 14.812
        & 30.529
        & 55.217
        & 10.219
        & 16.982
        & 29.503
        & 22.926
        & 42.093
        & 102.996
        \\
        MCTS-AHD
        & 14.716
        & 30.503
        & 55.146
        & 9.231
        & 15.618
        & 27.672
        & 23.067
        & 42.214
        & 103.074
        \\
        \midrule
        \multicolumn{10}{c}{
            \textit{Local-model adaptation (with fine-tuning)}
        }
        \\
        \midrule
        EvoTune
        & 14.236
        & 29.831
        & 53.417
        & 9.985
        & 16.898
        & 29.551
        & 22.325
        & 40.571
        & 99.720
        \\
        CALM
        & 14.982
        & 30.641
        & 55.613
        & 9.561
        & 16.164
        & 28.736
        & 23.017
        & 42.024
        & 102.331
        \\
        \textbf{MCTS-EPPL (Ours)}
        & \cellcolor{gray!20}\textbf{15.022}
        & \cellcolor{gray!20}\textbf{30.825}
        & \cellcolor{gray!20}\textbf{55.763}
        & \cellcolor{gray!20}9.213
        & \cellcolor{gray!20}15.464
        & \cellcolor{gray!20}27.161
        & {23.153}
        & \cellcolor{gray!20}{\textbf{42.394}}
        & \cellcolor{gray!20}{\textbf{103.530}}
        \\
        \bottomrule
    \end{tabular*}
\end{table}%
}

\subsection{On-Policy Preference Pair Construction}
\label{subsec:on_policy_pairs}

On-policy preference pairs are constructed from candidates generated by
the current model during the same node expansion. Because they share the
parent, operator, and input prompt, their objective values $f(h)$ are
directly comparable. All valid candidates are ranked, including those not
retained as MCTS nodes. We construct pairs only between adjacent candidates
in this ranking, rather than enumerating all pairwise combinations. For each
adjacent pair with different $f(h)$ values, the candidate with the smaller
value is chosen and the other rejected, forming a DPO example with their
shared prompt. Adjacent ties establish no strict preference, and invalid
candidates are excluded.

\paragraph{Search-Tree-Augmented Completion for On-Policy Candidates.}
For a current on-policy candidate without a strict local preference
(invalid or tied), we use it as rejected and retrieve a distinguishable
tree response from the elite set \texttt{node\_set} as chosen. After
excluding the parent, current candidate, $e2$ reference, objective ties,
and duplicate code, eligible responses are rank-sampled to favor better objective values.
Stochastic sampling avoids
repeatedly selecting the global best response and promotes diverse
competitive patterns while retaining a bias toward high-quality heuristics,
thereby reducing premature concentration on one heuristic family. A
strictly better response is preferred; otherwise, a different-objective
elite response provides a diversity-oriented alternative rather than a
strict performance preference. The pair uses the current expansion prompt.
Appendix~\ref{app:tree_fallback_sampling} gives the complete eligibility
and sampling rules.

\subsection{Search-Feedback Preference Pair Construction}
\label{subsec:search_feedback_pairs}

On-policy preferences compare the immediate quality of new candidates.
Search-feedback preferences use descendants to assess the future search
value of existing heuristics. Before expansion, we record the EPS ranking
of each affected ancestor among nodes sharing its input prompt. After
evaluating the candidates, we recompute EPS along the ancestor path and
update these rankings.

We construct a preference pair only when two nodes strictly reverse
order. We choose the node with the lower updated EPS and reject the other.
A tie before or after expansion yields no pair, nor does a change in
rank that preserves the nodes' relative order. For example, if the pre-expansion order is
$1\prec2\prec3\prec4$, the post-expansion order
$2\prec1\prec3\prec4$ yields only $2\prec1$, whereas
$2\prec3\prec1\prec4$ yields $2\prec1$ and $3\prec1$.
Such reversals reveal how further exploration revises earlier preferences
between heuristics. MCTS-EPPL uses these revised preferences in DPO to
train the generator to favor heuristics whose evolutionary potential
becomes apparent as search progresses.

\subsection{Iterative Preference Learning}
\label{subsec:iterative_learning}

After each parent-node expansion, the system collects the on-policy and
search-feedback preference pairs generated since the previous model
update. When the resulting training set is non-empty, the local model is
fine-tuned using DPO. To reduce the computational and memory costs of
continual training, we employ LoRA-based parameter-efficient
fine-tuning, keeping the base-model parameters frozen and updating only
the LoRA adapter weights, consistent with CALM~{\citep{huang2025calm}}.

After fine-tuning, the updated LoRA weights are loaded into the local
heuristic generator. The existing MCTS tree is preserved together with
its node relationships, candidate records, and descendant information.
The updated model then continues heuristic generation and tree
expansion, forming the iterative search--learning process shown in
Figure~\ref{fig:framework}.

\section{Experiments}
\label{sec:experiments}

\ACOResultsTable

\subsection{Experimental Setup}
\label{subsec:experimental_setup}

\paragraph{Optimization Problems.}
We evaluate MCTS-EPPL on four representative NP-hard combinatorial
optimization problems: the Orienteering Problem (OP), Capacitated
Vehicle Routing Problem (CVRP), Multiple Knapsack Problem (MKP), and
Traveling Salesman Problem (TSP). OP, CVRP, and MKP are evaluated under
the Ant Colony Optimization (ACO) framework, where the LLM designs
task-specific heuristic measures for guiding solution
construction~{\citep{dorigo2006ant,ye2023deepaco}}. TSP is evaluated under
the Guided Local Search (GLS) framework, where the generated heuristic
constructs the knowledge-guided penalty matrix used by
KGLS~{\citep{voudouris1999gls,arnold2019kgls}}. Detailed task definitions
and instance distributions are provided in
Appendix~\ref{app:experimental_details}.

\paragraph{Baselines.}
We compare MCTS-EPPL with ACO~{\citep{dorigo2006ant}},
DeepACO~{\citep{ye2023deepaco}}, EoH~{\citep{liu2024eoh}},
ReEvo~{\citep{ye2024reevo}}, MCTS-AHD~{\citep{zheng2025mctsahd}},
EvoTune~{\citep{surina2025evotune}}, and CALM~{\citep{huang2025calm}}.
EvoTune reports TSP-GLS but not ACO-guided heuristics, so we rerun it
under our common protocol~{\citep{surina2025evotune}}. EvoTune uses a budget of 22,400 outputs and updates every 400 iterations.
Under our 1,000-evaluation budget, we generate four candidates per iteration
instead of eight, matching CALM and MCTS-EPPL. The search ends before
iteration 400, so we update EvoTune every iteration for one DPO epoch
instead of two.
For TSP-GLS, we additionally compare
VRP-DACT~{\citep{ma2021dact}}, NeuOpt~{\citep{ma2023neuopt}},
NeuralGLS~{\citep{sui2024neuralgls}}, and GNNGLS~{\citep{hudson2022gnngls}}.
All LLM-based AHD methods use the same
seed heuristics, heuristic-evaluation datasets, and task-specific solver
configurations; the fixed heuristic interfaces and solver settings are
detailed in Appendix~\ref{app:general_frameworks}.

\flushbottom
\paragraph{Heuristic Selection and Testing.}
Following the single-output evaluation convention of MCTS-AHD and
CALM~{\citep{zheng2025mctsahd,huang2025calm}}, each independent search run
returns exactly one heuristic: the best-so-far candidate according to its
objective on the fixed heuristic-evaluation dataset $\mathcal{D}$. This
selection is completed before any test instance is accessed. The returned
heuristic is then evaluated on each corresponding test set, and results are
averaged over the three independently returned heuristics.

\newcommand{\ConvergenceFigureContent}{%
    \centering
    \includegraphics[width=\textwidth]
    {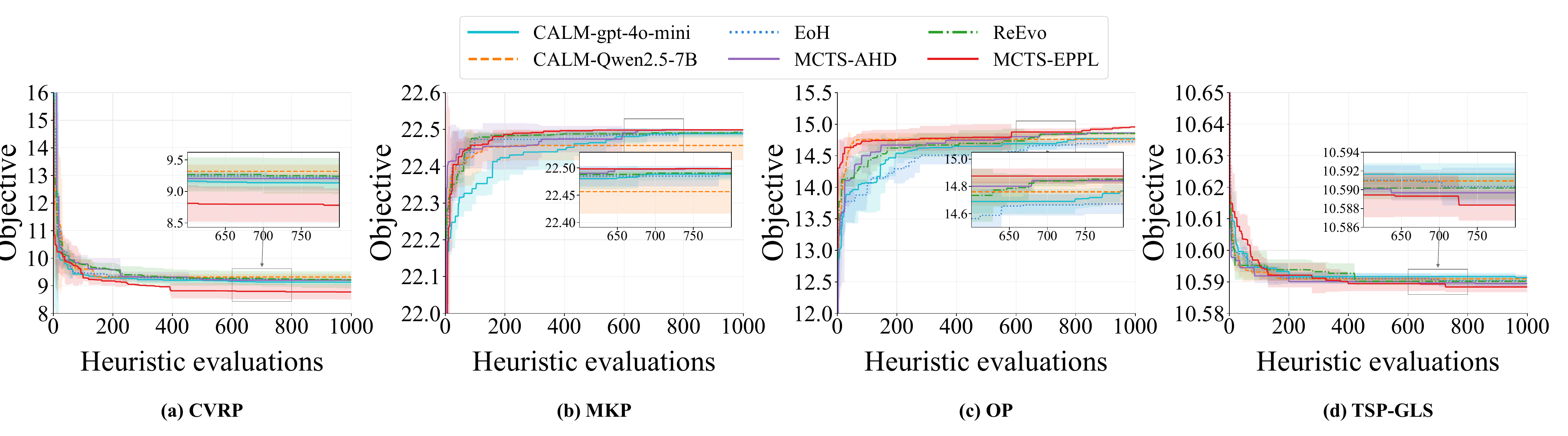}
    \caption{
    Convergence curves over heuristic evaluations for (a) CVRP, (b) MKP,
    (c) OP, and (d) TSP-GLS, averaged over three independent runs.
    Shaded bands show standard deviations, and insets highlight the
    late-evaluation region. Higher objectives are better for MKP and OP;
    lower objectives are better for CVRP and TSP-GLS.
    }
    \label{fig:cvrp_op_convergence}
}

\newcommand{\TSPResultsTableContent}{%
    \centering
    \footnotesize
    \setlength{\tabcolsep}{1.7pt}
    \renewcommand{\arraystretch}{1.08}
    \captionsetup{font=footnotesize,skip=2pt,aboveskip=0pt}
    \caption{
    TSP-GLS mean optimality gaps (\%) over three independent runs;
    lower values are better.
    }
    \label{tab:tsp_gls_results}
    \begin{tabular*}{\linewidth}{@{\extracolsep{\fill}}>{\raggedright\arraybackslash}p{0.32\linewidth}ccc}
        \toprule
        &
        \multicolumn{3}{c}{TSP-GLS}
        \\
        \cmidrule(lr){2-4}

        Methods
        & $N=100$
        & $N=200$
        & $N=500$
        \\
        \midrule

        Optimal
        & $0.0000\%$
        & $0.0000\%$
        & $0.0000\%$
        \\

        KGLS
        & $\mathbf{0.0034\%}$
        & $0.2270\%$
        & $0.9578\%$
        \\

        \midrule
        \multicolumn{4}{c}{
            \textit{NCO methods with the GLS general framework}
        }
        \\
        \midrule

        VRP-DACT
        & $1.7943\%$
        & $91.9267\%$
        & --
        \\

        NeuOpt
        & $0.2950\%$
        & $0.9152\%$
        & --
        \\

        NeuralGLS$^{\ast}$
        & $0.4700\%^{\ast}$
        & $3.6220\%^{\ast}$
        & --
        \\

        GNNGLS$^{\ast}$
        & $0.7050\%^{\ast}$
        & $3.5220\%^{\ast}$
        & --
        \\

        \midrule
        \multicolumn{4}{c}{
            \textit{LLM-based AHD: GPT-4o-mini}
        }
        \\
        \midrule

        EoH
        & $0.0065\%$
        & \cellcolor{gray!20}$\mathbf{0.2025\%}$
        & $0.9534\%$
        \\

        ReEvo
        & $0.0076\%$
        & $0.2210\%$
        & $0.9993\%$
        \\

        MCTS-AHD
        & $0.0060\%$
        & $0.2106\%$
        & $0.9495\%$
        \\

        CALM
        & $0.0082\%$
        & $0.2399\%$
        & $0.9132\%$
        \\

        \midrule
        \multicolumn{4}{c}{
            \textit{LLM-based AHD:
            Qwen2.5-7B-Instruct-INT4}
        }
        \\
        \midrule

        EvoTune
        & $0.0092\%$
        & $0.2575\%$
        & $0.9804\%$
        \\

        CALM
        & $0.0063\%$
        & $0.2165\%$
        & $0.8956\%$
        \\

        \textbf{MCTS-EPPL}
        & \cellcolor{gray!20}$0.0055\%$
        & $0.2103\%$
        & \cellcolor{gray!20}$\mathbf{0.8469\%}$
        \\

        \bottomrule
    \end{tabular*}

    \vspace{2pt}
    \begin{minipage}{1.0\linewidth}
        \scriptsize
        $^{\ast}$Values follow the corresponding ReEvo comparison.
    \end{minipage}
}

\paragraph{Implementation Settings.}
We use an INT4-quantized Qwen2.5-7B-Instruct model as the local
heuristic generator~{\citep{yang2024qwen25}}. DPO fine-tuning is performed
using the Unsloth framework~{\citep{han2023unsloth}} with LoRA
adapters~{\citep{hu2022lora}}, updating approximately 1.05\% of the model's
parameters; detailed training and inference settings are provided in
Appendix~\ref{app:llm_training_details}.

On all four tasks, we assign weights $1{:}2{:}2{:}1$ to $e2$, $m1$, $m2$, and $s1$, respectively. We sample $m1$ and $m2$ with probability $1/3$ each and $e2$ and $s1$ with $1/6$ each. Each regular expansion uses one operator to generate $n=4$ candidates and retains up to $k_{\mathrm{save}}=2$ of the best valid candidates. Progressive widening uses $e1$ at the virtual root and $e2$ elsewhere, retaining at most one valid child. Appendix~\ref{app:weight_reference} compares alternative weights. We set $\alpha_{\mathrm{EPS}}=1.0$ and $\beta_{\mathrm{EPS}}=0.8$.

\pagebreak
\begin{figure}[H]
    \centering
\ConvergenceFigureContent
\end{figure}
\begin{wraptable}[23]{r}{0.485\textwidth}
\vspace{-0.5\baselineskip}
\centering
\TSPResultsTableContent
\end{wraptable}

We initialize the virtual root with $N_I=4$ child nodes, each representing one heuristic.
We set the initial exploration coefficient to $\lambda_0=0.1$ and the
progressive-widening coefficient to $\alpha_{\mathrm{PW}}=0.25$.

The maximum evaluation time for each heuristic is 60 seconds. For all
problems and all LLM-based AHD methods, the total heuristic-evaluation
budget is fixed to $T=1000$.

\newcommand{\AblationResultsTableContent}{%
    \centering
    \setlength{\tabcolsep}{0.8pt}
    \renewcommand{\arraystretch}{0.94}
    \fontsize{7.7}{9}\selectfont
    \captionsetup{font=footnotesize,skip=3pt}
    \caption{
    OP-ACO ablations over five runs. Gap measures the mean percentage loss relative to the shared $1{:}2{:}2{:}1$ configuration. SD is the standard deviation of run-level gaps in percentage points.
    }
    \label{tab:op_aco_ablations}
    \begin{tabular*}{\linewidth}{@{\extracolsep{\fill}}llrc@{}}
        \toprule
        Ablation & Setting & Gap (\%)$\downarrow$ & SD \\
        \midrule
        \multicolumn{4}{c}{\textit{Learning and preference components}} \\
        \midrule
        MCTS-EPPL (full) & All components & \textbf{0.000\%} & \textbf{0.647\%} \\
        w/o on-policy pairs & Removed & 1.127\% & 1.360\% \\
        w/o tree-augmented completion & Removed & 0.503\% & 1.071\% \\
        w/o search-feedback pairs & Removed & 0.695\% & 0.833\% \\
        w/o DPO & No fine-tuning & 2.277\% & 1.597\% \\
        MCTS-AHD & Search-only & 1.634\% & 1.300\% \\
        \midrule
        \multicolumn{4}{c}{\textit{Retained candidates}} \\
        \midrule
        $k_{\mathrm{save}}=1$ & Shared weights & 0.650\% & 0.958\% \\
        $k_{\mathrm{save}}=2$ & Reference & \textbf{0.000\%} & \textbf{0.647\%} \\
        $k_{\mathrm{save}}=4$ & Shared weights & 2.355\% & 2.790\% \\
        \midrule
        \multicolumn{4}{c}{\textit{Operator weights}} \\
        \midrule
        Shared weights & $1:2:2:1$ & \textbf{0.000\%} & \textbf{0.647\%} \\
        Alternative & $4:2:1:1$ & 0.193\% & 0.268\% \\
        Uniform weights & $1:1:1:1$ & 0.471\% & 0.655\% \\
        w/o \texttt{e2} & $0:2:2:1$ & 1.839\% & 1.397\% \\
        w/o \texttt{m1} & $1:0:2:1$ & 0.901\% & 1.067\% \\
        w/o \texttt{m2} & $1:2:0:1$ & 1.358\% & 1.408\% \\
        w/o \texttt{s1} & $1:2:2:0$ & 1.187\% & 0.873\% \\
        \bottomrule
    \end{tabular*}
}

\subsection{Overall Performance}
\label{subsec:overall_performance}

\paragraph{ACO-Based Heuristic Design.}
Under the local-model setting, MCTS-EPPL achieves the best overall
result in five of the nine task--scale settings and the best LLM-based
AHD result in eight of nine (Table~\ref{tab:aco_results}). MCTS-EPPL outperforms all GPT-4o-mini-based
AHD baselines across all nine settings. Its best overall results cover
all OP scales and MKP with $N=200$ and $N=500$. DeepACO remains strongest
across the three CVRP scales, whereas the Qwen2.5-7B-based EoH variant
attains the best overall result on MKP with $N=100$.

\paragraph{Search Convergence.}
Figure~\ref{fig:cvrp_op_convergence} indicates gains in both early-search
efficiency and late-stage solution quality. MCTS-EPPL improves rapidly
early in search and continues to improve after most competing methods
plateau. By the late stage, it attains the lowest mean CVRP objective and
the highest mean OP objective. EoH, ReEvo, and MCTS-AHD use GPT-4o-mini
via API; CALM is evaluated with both GPT-4o-mini and the locally deployed
Qwen2.5-7B-Instruct-INT4 model, which is also used by MCTS-EPPL.
Figure~\ref{fig:cvrp_op_convergence} reports the same convergence view
across all four tasks.

\paragraph{GLS-Based Heuristic Design.}
Table~\ref{tab:tsp_gls_results} shows that MCTS-EPPL outperforms
CALM and EvoTune at all three TSP scales. Its gaps are $0.0055\%$,
$0.2103\%$, and $0.8469\%$, compared with EvoTune's
$0.0092\%$, $0.2575\%$, and $0.9804\%$, respectively. MCTS-EPPL
achieves the best LLM-based result at $N=100$ and $N=500$, and ranks
second at $N=200$, behind EoH ($0.2025\%$). At $N=500$, it also
yields the lowest gap among all compared methods except the Optimal
reference.
\par\medskip

\begin{figure}[!t]
    \centering
    \includegraphics[width=\textwidth]
    {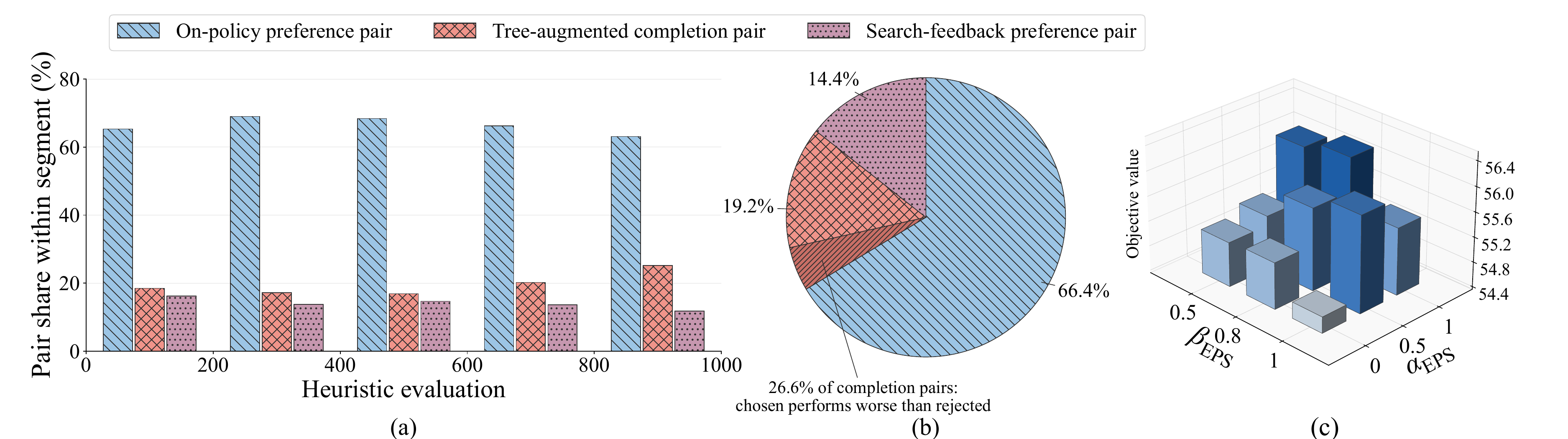}
    \caption{
    Preference-pair composition and EPS sensitivity on OP-ACO. Panels
    (a) and (b) show stage-wise and overall pair composition; panel (c)
    shows EPS sensitivity. In (b), the darker completion slice marks the
    26.6\% of completion pairs whose chosen heuristic performs worse than the
    rejected heuristic in the immediate evaluation. Results are averaged over three runs.
    }
    \label{fig:pair_type_proportions}
\label{fig:eps_sensitivity}
\end{figure}

{\paragraph{Search-Feedback Signals.} Replacing $Q$ with EPS improves mean performance on OP and CVRP (Table~\ref{tab:main_eps_q}). Only the feedback signal changes in this comparison. MCTS-EPPL also outperforms MCTS+DPO at comparable preference-pair counts (Table~\ref{tab:main_pair_control}). At the same evaluation budget, MCTS-EPPL achieves a better final mean search objective than MCTS+DPO on all four tasks (Figure~\ref{fig:paired-dpo-eppl-convergence}). On CVRP, it improves over CALM with larger Qwen backbones (Figure~\ref{fig:extra-scale}). Less frequent DPO updates shorten CVRP search time at a small cost in solution quality (Figure~\ref{fig:extra-updates}). Appendix~\ref{app:arxiv_experiments} reports ten-run statistical tests, checkpoint comparisons, and training stability diagnostics.}

\subsection{Ablation Study}
\label{subsec:ablation_study}

\noindent
\begin{minipage}[t]{0.445\linewidth}
\setlength{\parskip}{6pt}
\vspace{0pt}
We conduct ablation experiments on OP-ACO to examine the contributions
of the preference-learning components, the number of retained
candidates, and the operator-weight configuration (Table~\ref{tab:op_aco_ablations}).
All reported relative gaps are averaged over five independent runs.

\paragraph{Learning and Preference Components.}
Among these components, removing DPO yields the largest mean gap
($2.277\%$), exceeding that of search-only MCTS-AHD ($1.634\%$).
Removing on-policy pairs, tree-augmented completion, and search-feedback
pairs yields gaps of $1.127\%$, $0.503\%$, and $0.695\%$, respectively.
These results highlight the contribution of iterative model adaptation
and the complementary roles of the preference signals. Among completion pairs, 26.6\% favor a heuristic with
worse immediate performance (Figure~\ref{fig:pair_type_proportions}),
providing supervision beyond immediate quality.

\end{minipage}\hfill
\begin{minipage}[t]{0.53\linewidth}
\vspace{0pt}
\captionsetup{type=table}
\AblationResultsTableContent
\end{minipage}\par

\paragraph{Number of Retained Candidates.}
With the shared weights, $k_{\mathrm{save}}=2$ performs best. Retaining one
or four candidates yields gaps of $0.650\%$ and $2.355\%$; the latter
also raises SD to $2.790$ percentage points versus $0.647$ for the
reference. Two candidates give the lowest mean gap and SD.

\paragraph{Operator Weights.}
The shared weights $1{:}2{:}2{:}1$ follow MCTS-AHD~\citep{zheng2025mctsahd}. In five OP runs, $4{:}2{:}1{:}1$ and uniform weights trail by $0.193\%$ and $0.471\%$. Removing $e2$ yields the largest gap ($1.839\%$), followed by $m2$ ($1.358\%$), $s1$ ($1.187\%$) and $m1$ ($0.901\%$). In Figure~\ref{fig:extra-sensitivity}(a), shared weights lead on MKP and TSP, $4{:}2{:}1{:}1$ on OP, and uniform weights on CVRP. The $1{:}2{:}2{:}1$ setting has the highest mean relative gain across the four tasks.

\par\smallskip
\paragraph{Sensitivity to EPS Parameters.}
Figure~\ref{fig:eps_sensitivity}(c) favors $\alpha_{\mathrm{EPS}}=1$
and $\beta_{\mathrm{EPS}}=0.8$. The former selects the best descendant
instead of averaging descendant objectives; the latter discounts deeper
evidence. Across tested $\alpha_{\mathrm{EPS}}$ values,
$\beta_{\mathrm{EPS}}=1$ performs worse than smaller values.

\par\smallskip
\paragraph{Computational Cost.}
Search takes 1.44 hours for CALM, 3.18 for MCTS-EPPL, and 13.25 for
EvoTune on the same hardware. Table~\ref{tab:computational_cost} in the
appendix reports mean/peak
incremental fine-tuning memory of 2.1/2.5, 2.2/2.7, and 3.9/6.2 GB
in the same order.

\FloatBarrier
\setlength{\columnsep}{10pt}

\section{Conclusion}
\label{sec:conclusion}

MCTS-EPPL uses the search tree to guide exploration and train the heuristic generator. On-policy comparisons capture immediate quality, while changes in ancestor rankings reveal which heuristics lead to stronger descendants. Across a range of combinatorial optimization tasks and problem sizes, MCTS-EPPL finds high-quality solutions and makes rapid gains early in the search. Ablation studies further show that combining immediate performance with feedback from descendants helps the generator produce more effective heuristics.

\raggedbottom
\setlength{\bibsep}{5.5pt plus 0.5pt minus 0.5pt}
\bibliographystyle{arxiv_preprint}
\bibliography{arxiv_references}

\clearpage
\appendix
\pdfbookmark[0]{Appendix}{appendix-start}
\begin{center}
{\LARGE\bfseries Appendix\par}
\end{center}

\section{Related Work}
\label{app:related_work}

This appendix provides the complete related-work discussion. The Introduction summarizes the lines most directly connected to our contribution, while the following sections place them in the broader contexts of algorithm discovery and preference-based model adaptation.

\subsection{LLM-Based Automatic Heuristic Design}
\label{app:related_work_ahd}

Large language models have recently emerged as flexible generators for automated algorithm and heuristic design. A systematic survey reviews this rapidly developing field from the perspectives of LLM roles, search strategies, prompting methods, and application domains~{\citep{liu2026survey}}. FunSearch combines a pretrained LLM with evolutionary program search and executable evaluation to discover high-performing programs~{\citep{romeraparedes2024funsearch}}. AlphaEvolve further develops this direction as a coding agent for scientific and algorithmic discovery~{\citep{novikov2025alphaevolve}}. EoH evolves both heuristic ideas and implementations~{\citep{liu2024eoh}}, ReEvo incorporates reflective feedback into evolutionary search~{\citep{ye2024reevo}}, and EoH-S extends the search target from individual heuristics to complementary heuristic sets~{\citep{liu2026eohs}}. MCTS-AHD organizes generated heuristics into a Monte Carlo search tree, preserving parent--descendant relationships to support more comprehensive exploration~{\citep{zheng2025mctsahd}}. Clade-AHD further aggregates descendant evaluations into clade-level Bayesian beliefs and applies Thompson sampling to guide exploration under limited evaluation budgets~{\citep{lai2026cladeahd}}. These search-centered methods use tree structure and descendant evidence primarily to improve search-level selection. In contrast, MCTS-EPPL converts descendant-induced ranking changes into model-level preference supervision and continually updates the local LLM.

\subsection{Tree-Search-Guided Preference Learning}
\label{app:related_work_tree_preferences}

Beyond AHD, tree search has been used to construct fine-grained preference supervision for LLM reasoning. MCTS-DPO uses MCTS look-ahead to decompose outcome rewards into step-level preference signals and iteratively updates the policy with DPO~{\citep{xie2024mctsdpo}}. SVPO likewise employs MCTS to annotate step-level preferences for mathematical reasoning and complements preference optimization with an explicitly trained value model~{\citep{chen2024svpo}}. These methods supervise intermediate reasoning steps using search-derived values. MCTS-EPPL instead targets executable heuristic discovery: it tracks descendant performance in an evolving AHD tree and constructs preferences when new descendant evidence changes the relative EPS rankings of existing heuristics.

\subsection{Learning to Adapt LLMs for Automatic Heuristic Design}
\label{app:related_work_adaptation}

Task-specific adaptation has improved LLM capabilities in code generation and optimization modeling~{\citep{jiang2026codegeneration,huang2025orlm}}. More broadly, reinforcement learning from human feedback (RLHF) optimizes language models using preference-derived rewards~{\citep{ouyang2022training}}, direct preference optimization (DPO) directly learns from preference pairs without explicitly training a reward model~{\citep{rafailov2023direct}}, and group relative policy optimization (GRPO) performs policy optimization using relative rewards within sampled groups~{\citep{shao2024deepseekmath}}. In AHD, EvoTune alternates evolutionary search with reinforcement-learning-based model updates~{\citep{surina2025evotune}}, CALM co-evolves heuristic search and a locally trainable LLM through performance feedback~{\citep{huang2025calm}}, and Fine-tuning Large Language Model for Automated Algorithm Design constructs performance-ranked preference pairs for DPO~{\citep{liu2025finetuning}}. These methods mainly derive supervision from the observed performance, reward, or ranking of generated candidates. In contrast, our method exploits the tree structure accumulated during MCTS: newly expanded descendants update the EPS values of existing nodes along the ancestor path, and the resulting changes in their local evolutionary-potential rankings are converted into search-feedback preference pairs for iterative model optimization.

\section{Optimization Tasks and Instance Distributions}
\label{app:experimental_details}
\label{app:task_definitions}
\setcounter{equation}{0}
\renewcommand{\theequation}{\thesection.\arabic{equation}}

This section defines the optimization tasks and instance distributions used
to evaluate generated heuristics. OP, CVRP, and MKP are solved within fixed
ACO frameworks, whereas TSP is solved using KGLS. Across all tasks, the
generated program supplies only a task-specific guidance signal, while
feasibility checks, solution construction, pheromone updates, local-search
operations, and computational budgets remain controlled by the fixed solver.
This interface-level separation follows the evaluation protocols commonly
adopted in recent LLM-based AHD studies
~{\citep{ye2024reevo,zheng2025mctsahd,huang2025calm}}.

\subsection{Optimization Tasks}
\label{app:optimization_tasks}

\paragraph{Orienteering Problem (OP).}

An OP instance contains $N$ nodes indexed by
$V=\{0,\ldots,N-1\}$, where node $0$ is the depot. Each non-depot
node $i$ has coordinate $\mathbf{x}_i$ and reward $p_i$, with
$p_0=0$. OP seeks a non-repeating depot-to-depot tour
$\pi=(v_0,v_1,\ldots,v_k,v_{k+1})$, where $v_0=v_{k+1}=0$,
that maximizes the collected reward under travel budget $B$:
\begin{equation}
    \max_{\pi}\ \sum_{t=1}^{k}p_{v_t}
    \quad \text{s.t.}\quad
    \sum_{t=0}^{k}d(v_t,v_{t+1})\leq B.
\end{equation}
Each non-depot node can be visited at most once, and $d(i,j)$ denotes
the Euclidean distance between nodes $i$ and $j$.

\paragraph{Capacitated Vehicle Routing Problem (CVRP).}

CVRP contains a depot $0$ and $N$ customers. Customer $i$ has demand
$q_i$, and each vehicle has capacity $C$. A solution is a collection of
depot-to-depot routes $\mathcal{R}$ that serves every customer exactly
once without exceeding the vehicle capacity:
\begin{equation}
    \min_{\mathcal{R}}\ \sum_{r\in\mathcal{R}}
    \sum_{(i,j)\in r}d(i,j)
    \quad \text{s.t.}\quad
    \sum_{i\in r}q_i\leq C,\quad \forall r\in\mathcal{R}.
\end{equation}

\paragraph{Multiple Knapsack Problem (MKP).}

For $N$ items with prizes $p_i$ and resource consumptions $w_{im}$
across $M$ knapsack dimensions, MKP selects a subset of items using
binary variables $z_i$:
\begin{equation}
    \max_{\mathbf{z}\in\{0,1\}^N}\ \sum_{i=1}^{N}p_i z_i
    \quad \text{s.t.}\quad
    \sum_{i=1}^{N}w_{im}z_i\leq 1,\quad m=1,\ldots,M.
\end{equation}
We use $M=5$ dimensions and normalize the capacity of every dimension
to one.

\paragraph{Traveling Salesman Problem (TSP).}

Given $N$ locations and their Euclidean distance matrix $D$, TSP seeks
a Hamiltonian cycle of minimum total length:
\begin{equation}
    \min_{\pi}\ \sum_{t=1}^{N}
    d\bigl(\pi_t,\pi_{(t\bmod N)+1}\bigr),
\end{equation}
where $\pi$ is a permutation of all locations. In the KGLS setting,
the generated component does not directly construct a tour. Instead, it
provides edge-level knowledge that guides a fixed local-search procedure,
following the GLS-based evaluation framework used in prior AHD
studies~{\citep{ye2024reevo,zheng2025mctsahd}}.

\subsection{Instance Distributions}
\label{app:instance_distributions}

The evaluation dataset and test sets are independently sampled from the
same task-specific distributions. This preserves a common problem
distribution while ensuring that test instances do not contribute to MCTS
selection, preference construction, or model optimization.

\paragraph{OP-ACO.}

The coordinates of all $N$ nodes, including the depot, are sampled
independently from $[0,1]^2$. The reward of each non-depot node is
determined by its distance to the depot:
\begin{equation}
    p_i=
    \frac{
        1+\left\lfloor
        99d(i,0)/\max_{j\neq 0}d(j,0)
        \right\rfloor
    }{100},
    \qquad i\neq 0.
\end{equation}
The travel budget is selected according to the instance size:
\begin{equation}
    B=
    \begin{cases}
        3, & N\leq 50,\\
        4, & 50<N\leq 100,\\
        5, & 100<N\leq 200,\\
        6, & 200<N\leq 300,\\
        7, & N>300.
    \end{cases}
\end{equation}

\paragraph{CVRP-ACO.}

The depot is fixed at $(0.5,0.5)$, while the coordinates of the
$N$ customers are sampled independently from $[0,1]^2$. Customer
demands are independently drawn from $\{1,\ldots,9\}$, and the vehicle
capacity is fixed to $C=50$.

\paragraph{MKP-ACO.}

Item prizes and raw resource consumptions are sampled independently from
$\mathcal{U}(0,1)$. For each resource dimension, its capacity is sampled
uniformly between the largest individual consumption and the sum of all
item consumptions in that dimension. The item consumptions are subsequently
divided by the sampled capacity, yielding the unit-capacity formulation
defined in Appendix~\ref{app:task_definitions}.

\paragraph{TSP-GLS.}

The coordinates of the $N$ locations are sampled independently from
$[0,1]^2$, and pairwise Euclidean distances define the TSP instance.
The resulting distance matrix is passed unchanged to both KGLS and the
generated knowledge-matrix function.

\section{Solver Frameworks and Heuristic Interfaces}
\label{app:general_frameworks}
\setcounter{equation}{0}
\renewcommand{\theequation}{\thesection.\arabic{equation}}

Each generated program returns only task-specific heuristic scores or
penalties through a fixed interface. The solver enforces task constraints,
applies feasibility masks, handles infeasible solutions, and controls
the stopping criteria and evaluation budget. All other construction and
local-search operations remain fixed. Similar
restricted heuristic interfaces are adopted in prior LLM-based AHD
studies~{\citep{ye2024reevo,zheng2025mctsahd,huang2025calm}}.

\subsection{Common ACO Framework}
\label{app:common_aco_framework}

For OP, CVRP, and MKP, the generated function returns non-negative
desirability information $\eta$. At construction state $s$, the solver
samples an action $a$ from the feasible action set $\mathcal{A}(s)$
according to
\begin{equation}
    P(a\mid s)=
    \frac{
        \tau_a^{\alpha}\eta_a^{\beta}
    }{
        \sum_{b\in\mathcal{A}(s)}
        \tau_b^{\alpha}\eta_b^{\beta}
    },
    \qquad a\in\mathcal{A}(s),
\end{equation}
where $\tau$ denotes pheromone information. In OP and CVRP, an action
corresponds to a transition between nodes, whereas in MKP it corresponds
to selecting an item. Infeasible actions are masked and assigned zero
probability.

Pheromone values are uniformly initialized and updated after each
construction iteration according to a fixed task-specific rule. Across the
three ACO tasks, the pheromone decay factor is fixed to $0.9$, with
$\alpha=\beta=1$. CVRP deposits pheromone according to the inverse route
cost, whereas OP and MKP use
\begin{equation}
    Q=\frac{1}{\sum_i p_i}
\end{equation}
as the fixed pheromone-scaling coefficient. These parameters, together
with all feasibility and solution-construction operations, are inaccessible
to the generated heuristic.

\subsection{Task-Specific ACO Interfaces}
\label{app:task_specific_aco_interfaces}

\paragraph{OP-ACO.}

The generated function receives the reward vector, distance matrix, and
travel budget and returns an $N\times N$ edge-desirability matrix.
During solution construction, the solver masks previously visited nodes
and any candidate for which the current traveled distance, the transition
to that candidate, and the required return to the depot would exceed the
travel budget. A dummy node terminates the route when no feasible real
node remains.

\paragraph{CVRP-ACO.}

The generated function receives the distance matrix, node coordinates,
customer demands, and vehicle capacity and returns an edge-desirability
matrix over the depot and customer nodes. Capacity-infeasible customers
are masked by the solver. Returning to the depot closes the current route
and resets the used vehicle capacity, while one-time customer service is
enforced by the fixed visit mask.

\paragraph{MKP-ACO.}

The generated function receives the item-prize vector and the
$N\times M$ resource-consumption matrix and returns one desirability
value per item. Any item whose inclusion would violate at least one
remaining resource capacity is masked. A dummy item terminates construction
when no feasible real item remains.

\subsection{KGLS Interface for TSP}
\label{app:kgls_interface}

For TSP, the generated function receives the Euclidean distance matrix and
returns an $N\times N$ knowledge matrix $H$. KGLS maintains the current
tour, the best tour found so far, and accumulated edge penalties $P_{ij}$.
During perturbation, the quantity
\begin{equation}
    \frac{H_{ij}}{1+P_{ij}}
\end{equation}
determines the relative priority of candidate edges for penalization.
The fixed implementation subsequently applies perturbation, 2-opt, and
relocation operations. Large values in $H$ therefore assign greater
penalization priority to the corresponding edges, while the tour
representation and local-improvement procedure remain unchanged.

\section{Evaluation and Reporting Protocol}
\label{app:evaluation_protocols}
\setcounter{equation}{0}
\renewcommand{\theequation}{\thesection.\arabic{equation}}
\setcounter{table}{0}
\renewcommand{\thetable}{\thesection.\arabic{table}}

\subsection{Evaluation and Test Datasets}
\label{app:evaluation_test_datasets}

At the beginning of each independent run, a heuristic-evaluation dataset
$\mathcal{D}$ is sampled and kept fixed throughout heuristic search and
model optimization. Every generated candidate is evaluated on the same
instances, reducing instance-sampling variation in MCTS selection, EPS
updates, and preference construction. This fixed-dataset protocol follows
the controlled evaluation settings used in MCTS-AHD and
CALM~{\citep{zheng2025mctsahd,huang2025calm}}.

For the corresponding independent runs, all compared methods use the same
evaluation instances and test instances. We reserve independently generated
test sets for final evaluation after heuristic search and model optimization. Table~\ref{tab:appendix_dataset_summary}
summarizes the evaluation dataset and test scales.

\begin{table}[t]
    \centering
    \small
    \caption{
    Evaluation datasets and test sets. Each OP-ACO, CVRP-ACO, and MKP-ACO
    test set contains $64$ instances. The TSP-GLS test sets contain
    $1{,}000$ instances at $N\in\{100,200\}$ and $64$ instances at
    $N=500$.
    }
    \label{tab:appendix_dataset_summary}
    \begin{tabular*}{\textwidth}{@{\extracolsep{\fill}}lcc}
        \toprule
        Task
        & Evaluation dataset $\mathcal{D}$
        & Test sets
        \\
        \midrule
        OP-ACO
        & $5$ instances at $N=50$
        & $N\in\{50,100,200\}$
        \\
        CVRP-ACO
        & $10$ instances at $N=50$
        & $N\in\{50,100,200\}$
        \\
        MKP-ACO
        & $5$ instances at $N=100$ with $M=5$
        & $N\in\{100,200,500\}$ with $M=5$
        \\
        TSP-GLS
        & $10$ instances at $N=200$
        & $N\in\{100,200,500\}$
        \\
        \bottomrule
    \end{tabular*}
\end{table}

\subsection{Heuristic-Evaluation and Testing Budgets}
\label{app:heuristic_testing_budgets}

Heuristic evaluation and final testing use the same fixed solver
implementations. Their computational budgets differ for selected tasks,
following the evaluation practice used in MCTS-AHD and related AHD
studies~{\citep{ye2024reevo,zheng2025mctsahd,huang2025calm}}.
Table~\ref{tab:appendix_solver_budgets} summarizes the generated outputs
and solver budgets used during heuristic evaluation and testing.

\begin{table}[t]
    \centering
    \scriptsize
    \setlength{\tabcolsep}{2.0pt}
    \caption{
    Generated heuristic interfaces and solver budgets used for heuristic
    evaluation and testing.
    }
    \label{tab:appendix_solver_budgets}
    \begin{tabular*}{\textwidth}{@{\extracolsep{\fill}}lccc}
        \toprule
        Task
        & Generated output
        & Heuristic evaluation
        & Testing
        \\
        \midrule
        OP-ACO
        & $N\times N$ edge-desirability matrix
        & $20$ ants, $50$ iterations
        & $20$ ants, $50$ iterations
        \\
        CVRP-ACO
        & Edge-desirability matrix
        & $30$ ants, $100$ iterations
        & $30$ ants, $500$ iterations
        \\
        MKP-ACO
        & $N$-dimensional item-desirability vector
        & $10$ ants, $50$ iterations
        & $10$ ants, $50$ iterations
        \\
        TSP-GLS
        & $N\times N$ knowledge matrix
        & $30$ perturbation moves,
          $1{,}200$ iterations
        & $30$ perturbation moves,
          $1{,}200$ iterations
        \\
        \bottomrule
    \end{tabular*}
\end{table}

As described in Appendix~\ref{app:common_aco_framework}, all three ACO tasks use a pheromone decay
factor of $0.9$ and $\alpha=\beta=1$. CVRP deposits pheromone in
proportion to the inverse route cost, while OP and MKP use
$Q=1/\sum_i p_i$ as the pheromone-scaling coefficient. The LLM cannot
modify these parameters, the task-specific feasibility masks, or the
solution-construction procedures.

A generated candidate that cannot complete its evaluation on the full
dataset $\mathcal{D}$ within $60$ seconds is treated as invalid. The
total budget is $T=1000$ heuristic evaluations, including valid candidates
that are evaluated but not retained as MCTS nodes.

\subsection{Unified Test Protocol}
\label{app:unified_test_protocol}

All baseline heuristics and the heuristics produced by our method are
tested using the same test sets, solver implementations, feasibility rules,
and computational budgets specified in
Tables~\ref{tab:appendix_dataset_summary}
and~\ref{tab:appendix_solver_budgets}.

For each LLM-based method, we conduct three independent heuristic-search
runs. MCTS-AHD formalizes its output as the best code found under the
evaluation budget, while CALM returns the best-so-far heuristic after its
search rounds~{\citep{zheng2025mctsahd,huang2025calm}}. Following this
single-output protocol, we select the heuristic with the best objective
value on the fixed search dataset $\mathcal{D}$ at the end of each run.
We then evaluate each selected heuristic on the full corresponding
held-out test set and report the mean across all three runs.

\section{LLM Inference and DPO Fine-Tuning Details}
\label{app:llm_training_details}

Following prior studies that adapt a local LLM during automatic heuristic
design~{\citep{huang2025calm,surina2025evotune}}, this section reports the
model quantization, parameter-efficient adaptation, DPO optimization,
inference configuration, and computational hardware used in our
implementation.

\subsection{Quantized Model and LoRA Adaptation}
\label{app:quantized_lora}

We use Qwen2.5-7B-Instruct as the local heuristic generator and load the
model in 4-bit precision for both heuristic generation and DPO fine-tuning.
The base-model parameters remain frozen, while LoRA adapters are applied to
the attention projection layers
$\{\texttt{q\_proj},\texttt{k\_proj},\texttt{v\_proj},
\texttt{o\_proj}\}$ and the feed-forward projection layers
$\{\texttt{gate\_proj},\texttt{up\_proj},\texttt{down\_proj}\}$.
We set the LoRA rank to $r=32$ and the scaling parameter to
$\alpha_{\mathrm{LoRA}}=64$.

\subsection{DPO Optimization}
\label{app:dpo_optimization}

We implement DPO fine-tuning using Unsloth and TRL 0.24.0. Each iterative
update trains the model for one epoch with a per-device batch size of one.
Since the number of preference pairs varies across updates, the number of
gradient-accumulation steps is dynamically set to the number of pairs in
the current update. The gradients of all available pairs are therefore
accumulated before the corresponding parameter update.

We use an 8-bit AdamW optimizer with a learning rate of
$5\times10^{-5}$, $(\beta_1,\beta_2)=(0.9,0.99)$, and weight decay
$0.1$. The learning rate remains constant without warmup, and the maximum
gradient norm is set to $0.1$. We use the standard sigmoid DPO objective
with $\beta_{\mathrm{DPO}}=0.1$ and no label smoothing. The reference
log-probabilities are computed through the adapter-disabled reference path,
without loading a separate reference model.

The maximum sequence length is $4{,}096$ tokens, with upper bounds of
$4{,}000$ tokens for the prompt and $1{,}000$ tokens for the completion.
For each update, the effective sequence length is adjusted according to
the actual token lengths of the preference pairs without exceeding these
limits. All DPO updates are performed using BF16 precision.

\subsection{DPO Preference-Pair Representation}
\label{app:dpo_pair_representation}

Each DPO training example consists of a shared prompt together with a
chosen completion and a rejected completion. The prompt is the original
operator-specific prompt used to generate the corresponding candidates.
It is recorded when the child candidates are generated and reused directly
during DPO data construction without rewriting or replacing it with a
global prompt template.

Depending on the current MCTS action, the prompt contains the task
description and function interface, the parent or reference algorithms
selected by the action, the corresponding evolutionary instruction, and
the common output-format requirements. The complete prompt templates for
actions \texttt{i1}, \texttt{e1}, \texttt{e2}, \texttt{m1},
\texttt{m2}, and \texttt{s1} are provided in
Appendix~\ref{app:mcts_action_prompts}.

The chosen and rejected completions share the same prompt and follow a
common response structure. Each completion contains the natural-language
description of the candidate algorithm enclosed in braces, followed by
its complete Python implementation. Whenever available, the original
model response recorded during generation is retained. Otherwise, the
completion is reconstructed from the stored algorithm description and
code using the same format.

\begin{lstlisting}[
    style=seedpython,
    language={},
    numbers=none,
    basicstyle=\ttfamily\footnotesize,
    xleftmargin=2pt,
    framexleftmargin=0pt
]
Prompt:
{ORIGINAL_OPERATOR_SPECIFIC_PROMPT}

Chosen:
{CHOSEN_ALGORITHM_DESCRIPTION}

[Python code]
{CHOSEN_ALGORITHM_CODE}

Rejected:
{REJECTED_ALGORITHM_DESCRIPTION}

[Python code]
{REJECTED_ALGORITHM_CODE}
\end{lstlisting}

The preference-construction rules determine which candidate is assigned
as chosen and which is assigned as rejected. Standard on-policy pairs are
restricted to adjacent candidates in the objective-value ranking. Pairing
both completions with the identical historical prompt ensures that DPO
compares alternative responses generated under the same task, operator,
and reference context. For tree-augmented completion, the current on-policy
candidate is paired with a retrieved tree response under the current
expansion prompt; the retrieved response may originate from an earlier
generation context.

\subsection{Rank-Based Tree-Fallback Sampling}
\label{app:tree_fallback_sampling}

For search-tree-augmented completion for on-policy candidates, the
eligible fallback candidates in \texttt{node\_set} are sorted in ascending
order of their objective values. Since lower objective values are better in
our setting, their ranks are $r=0,1,\ldots,N-1$, where $N$ is the size of
the current fallback candidate pool. We assign the candidate at rank $r$
the unnormalized weight
\begin{equation}
w_r = \frac{1}{N+r+1}.
\end{equation}
The chosen response is then sampled according to the normalized
rank-based probability
\begin{equation}
P(r) = \frac{w_r}{\sum_{j=0}^{N-1} w_j}
= \frac{\frac{1}{N+r+1}}
{\sum_{j=0}^{N-1}\frac{1}{N+j+1}}.
\end{equation}
This distribution assigns higher sampling probability to candidates with
better objective values while retaining nonzero probability for the other
eligible tree nodes.

\subsection{vLLM Inference}
\label{app:vllm_inference}

Heuristic generation is performed using vLLM. The maximum model context
length and the maximum number of batched tokens are both set to $4{,}096$.
Prefix caching and CUDA graph execution are enabled to reduce repeated
prompt-processing and generation overhead.

\subsection{Computational Hardware}
\label{app:computational_hardware}

All experiments are conducted on a server equipped with two NVIDIA GeForce
RTX 4090 GPUs, each with $24$~GB of memory, and two Intel Xeon Silver 4216
CPUs. The CPUs provide $32$ physical cores and $64$ hardware threads in
total.

\definecolor{mctspromptblue}{RGB}{5,5,92}
\definecolor{mctspromptgray}{RGB}{246,246,246}
\definecolor{mctstaskgreen}{RGB}{55,130,55}
\definecolor{mctsactionred}{RGB}{220,35,35}
\definecolor{mctsinputorange}{RGB}{230,135,15}
\definecolor{mctsfuncblue}{RGB}{0,120,190}
\definecolor{mctsplaceholdergray}{RGB}{130,130,130}

\newcommand{\promptplaceholder}[1]{%
    \textcolor{mctsplaceholdergray}{\texttt{\{#1\}}}%
}

\newtcolorbox{mctsactionprompt}[1]{
    enhanced,
    breakable,
    colback=mctspromptgray,
    colframe=mctspromptblue,
    colbacktitle=mctspromptblue,
    coltitle=white,
    fonttitle=\bfseries,
    title={#1},
    boxrule=0.8pt,
    arc=4mm,
    outer arc=4mm,
    left=8pt,
    right=8pt,
    top=9pt,
    bottom=9pt,
    before skip=8pt,
    after skip=12pt,
    attach boxed title to top left={
        xshift=0mm,
        yshift=0mm
    },
    boxed title style={
        colback=mctspromptblue,
        colframe=mctspromptblue,
        boxrule=0pt,
        arc=3mm,
        left=8pt,
        right=8pt,
        top=6pt,
        bottom=6pt
    }
}

\section{Prompt Templates for MCTS Actions}
\label{app:mcts_action_prompts}

MCTS-AHD employs six distinct actions, \texttt{i1}, \texttt{e1},
\texttt{e2}, \texttt{m1}, \texttt{m2}, and \texttt{s1}, for MCTS
initialization and expansion~{\citep{zheng2025mctsahd}}. The following
templates retain the prompts used in the implementation, while replacing
task-dependent and run-dependent contents with placeholders.

\subsection{Initial Action \texttt{i1}}
\label{app:prompt_i1}

\begin{mctsactionprompt}{Prompt for Action \texttt{i1}}
\small
\textcolor{mctstaskgreen}{
\promptplaceholder{TASK\_DESCRIPTION}
}

\medskip

First, describe the design idea and main steps of your algorithm in one
sentence. The description must be inside a brace outside the code
implementation. Next, implement it in Python as a function named
\textcolor{mctsfuncblue}{
`\promptplaceholder{FUNCTION\_NAME}'
}.

This function should accept
\textcolor{mctsinputorange}{
\promptplaceholder{NUMBER\_OF\_INPUTS}
}
input(s):
\textcolor{mctsinputorange}{
\promptplaceholder{FUNCTION\_INPUTS}
}.
The function should return
\textcolor{mctsinputorange}{
\promptplaceholder{NUMBER\_OF\_OUTPUTS}
}
output(s):
\textcolor{mctsinputorange}{
\promptplaceholder{FUNCTION\_OUTPUTS}
}.
\textcolor{mctstaskgreen}{
\promptplaceholder{INPUT\_OUTPUT\_INFORMATION}
}
\promptplaceholder{OTHER\_INFORMATION}

\medskip

Do not give additional explanations.
\end{mctsactionprompt}

\subsection{Crossover Action \texttt{e1}}
\label{app:prompt_e1}

\begin{mctsactionprompt}{Prompt for Action \texttt{e1}}
\small
\textcolor{mctstaskgreen}{
\promptplaceholder{TASK\_DESCRIPTION}
}

\medskip

\textcolor{mctsactionred}{
I have \promptplaceholder{NUMBER\_OF\_ALGORITHMS} existing algorithms
with their codes as follows:
}

\medskip

No.1 algorithm's description, its corresponding code and its objective
value are:

\promptplaceholder{ALGORITHM\_1\_DESCRIPTION}

\promptplaceholder{ALGORITHM\_1\_CODE}

Objective value:
\promptplaceholder{ALGORITHM\_1\_OBJECTIVE\_VALUE}

\medskip

\centerline{\(\cdots\)}

\medskip

No.\promptplaceholder{NUMBER\_OF\_ALGORITHMS} algorithm's description,
its corresponding code and its objective value are:

\promptplaceholder{ALGORITHM\_K\_DESCRIPTION}

\promptplaceholder{ALGORITHM\_K\_CODE}

Objective value:
\promptplaceholder{ALGORITHM\_K\_OBJECTIVE\_VALUE}

\medskip

\textcolor{mctsactionred}{
Please create a new algorithm that has a totally different form from the
given algorithms. Try generating codes with different structures, flows
or algorithms. The new algorithm should have a relatively low objective
value.
}

\medskip

First, describe the design idea and main steps of your algorithm in one
sentence. The description must be inside a brace outside the code
implementation. Next, implement it in Python as a function named
\textcolor{mctsfuncblue}{
`\promptplaceholder{FUNCTION\_NAME}'
}.

This function should accept
\textcolor{mctsinputorange}{
\promptplaceholder{NUMBER\_OF\_INPUTS}
}
input(s):
\textcolor{mctsinputorange}{
\promptplaceholder{FUNCTION\_INPUTS}
}.
The function should return
\textcolor{mctsinputorange}{
\promptplaceholder{NUMBER\_OF\_OUTPUTS}
}
output(s):
\textcolor{mctsinputorange}{
\promptplaceholder{FUNCTION\_OUTPUTS}
}.
\textcolor{mctstaskgreen}{
\promptplaceholder{INPUT\_OUTPUT\_INFORMATION}
}
\promptplaceholder{OTHER\_INFORMATION}

\medskip

Do not give additional explanations.
\end{mctsactionprompt}

\subsection{Crossover Action \texttt{e2}}
\label{app:prompt_e2}

\begin{mctsactionprompt}{Prompt for Action \texttt{e2}}
\small
\textcolor{mctstaskgreen}{
\promptplaceholder{TASK\_DESCRIPTION}
}

\medskip

\textcolor{mctsactionred}{
I have \promptplaceholder{NUMBER\_OF\_ALGORITHMS} existing algorithms
with their codes and objective values as follows:
}

\medskip

No.1 algorithm's description, its corresponding code and its objective
value are:

\promptplaceholder{ALGORITHM\_1\_DESCRIPTION}

\promptplaceholder{ALGORITHM\_1\_CODE}

Objective value:
\promptplaceholder{ALGORITHM\_1\_OBJECTIVE\_VALUE}

\medskip

No.\promptplaceholder{NUMBER\_OF\_ALGORITHMS} algorithm's description,
its corresponding code and its objective value are:

\promptplaceholder{ALGORITHM\_K\_DESCRIPTION}

\promptplaceholder{ALGORITHM\_K\_CODE}

Objective value:
\promptplaceholder{ALGORITHM\_K\_OBJECTIVE\_VALUE}

\medskip

\textcolor{mctsactionred}{
Please create a new algorithm that has a similar form to the
No.\promptplaceholder{NUMBER\_OF\_ALGORITHMS} algorithm and is inspired
by the No.1 algorithm. The new algorithm should have a objective value
lower than both algorithms.
}

\medskip

Firstly, list the common ideas in the No.1 algorithm that may give good
performances. Secondly, based on the common idea, describe the design idea
based on the No.\promptplaceholder{NUMBER\_OF\_ALGORITHMS} algorithm and
main steps of your algorithm in one sentence. The description must be
inside a brace. Thirdly, implement it in Python as a function named
\textcolor{mctsfuncblue}{
`\promptplaceholder{FUNCTION\_NAME}'
}.

This function should accept
\textcolor{mctsinputorange}{
\promptplaceholder{NUMBER\_OF\_INPUTS}
}
input(s):
\textcolor{mctsinputorange}{
\promptplaceholder{FUNCTION\_INPUTS}
}.
The function should return
\textcolor{mctsinputorange}{
\promptplaceholder{NUMBER\_OF\_OUTPUTS}
}
output(s):
\textcolor{mctsinputorange}{
\promptplaceholder{FUNCTION\_OUTPUTS}
}.
\textcolor{mctstaskgreen}{
\promptplaceholder{INPUT\_OUTPUT\_INFORMATION}
}
\promptplaceholder{OTHER\_INFORMATION}

\medskip

Do not give additional explanations.
\end{mctsactionprompt}

\subsection{Mutation Action \texttt{m1}}
\label{app:prompt_m1}

\begin{mctsactionprompt}{Prompt for Action \texttt{m1}}
\small
\textcolor{mctstaskgreen}{
\promptplaceholder{TASK\_DESCRIPTION}
}

\medskip

I have one algorithm with its code as follows.

\medskip

Algorithm's description:
\promptplaceholder{PARENT\_ALGORITHM\_DESCRIPTION}

\medskip

Code:

\promptplaceholder{PARENT\_ALGORITHM\_CODE}

\medskip

\textcolor{mctsactionred}{
Please create a new algorithm that has a different form but can be a
modified version of the provided algorithm. Attempt to introduce more
novel mechanisms and new equations or programme segments.
}

\medskip

First, describe the design idea based on the provided algorithm and main
steps of the new algorithm in one sentence. The description must be inside
a brace outside the code implementation. Next, implement it in Python as
a function named
\textcolor{mctsfuncblue}{
`\promptplaceholder{FUNCTION\_NAME}'
}.

This function should accept
\textcolor{mctsinputorange}{
\promptplaceholder{NUMBER\_OF\_INPUTS}
}
input(s):
\textcolor{mctsinputorange}{
\promptplaceholder{FUNCTION\_INPUTS}
}.
The function should return
\textcolor{mctsinputorange}{
\promptplaceholder{NUMBER\_OF\_OUTPUTS}
}
output(s):
\textcolor{mctsinputorange}{
\promptplaceholder{FUNCTION\_OUTPUTS}
}.
\textcolor{mctstaskgreen}{
\promptplaceholder{INPUT\_OUTPUT\_INFORMATION}
}
\promptplaceholder{OTHER\_INFORMATION}

\medskip

Do not give additional explanations.
\end{mctsactionprompt}

\subsection{Mutation Action \texttt{m2}}
\label{app:prompt_m2}

\begin{mctsactionprompt}{Prompt for Action \texttt{m2}}
\small
\textcolor{mctstaskgreen}{
\promptplaceholder{TASK\_DESCRIPTION}
}

\medskip

I have one algorithm with its code as follows.

\medskip

Algorithm's description:
\promptplaceholder{PARENT\_ALGORITHM\_DESCRIPTION}

\medskip

Code:

\promptplaceholder{PARENT\_ALGORITHM\_CODE}

\medskip

\textcolor{mctsactionred}{
Please identify the main algorithm parameters and help me in creating a
new algorithm that has different parameter settings to equations compared
to the provided algorithm.
}

\medskip

First, describe the design idea based on the provided algorithm and main
steps of the new algorithm in one sentence. The description must be inside
a brace outside the code implementation. Next, implement it in Python as
a function named
\textcolor{mctsfuncblue}{
`\promptplaceholder{FUNCTION\_NAME}'
}.

This function should accept
\textcolor{mctsinputorange}{
\promptplaceholder{NUMBER\_OF\_INPUTS}
}
input(s):
\textcolor{mctsinputorange}{
\promptplaceholder{FUNCTION\_INPUTS}
}.
\textcolor{mctstaskgreen}{
\promptplaceholder{INPUT\_OUTPUT\_INFORMATION}
}
\promptplaceholder{OTHER\_INFORMATION}

\medskip

Do not give additional explanations.
\end{mctsactionprompt}

\subsection{Tree Path Reasoning Action \texttt{s1}}
\label{app:prompt_s1}

\begin{mctsactionprompt}{Prompt for Action \texttt{s1}}
\small
\textcolor{mctstaskgreen}{
\promptplaceholder{TASK\_DESCRIPTION}
}

\medskip

\textcolor{mctsactionred}{
I have \promptplaceholder{NUMBER\_OF\_ALGORITHMS} existing algorithms
with their codes and objective values as follows:
}

\medskip

No.1 algorithm's description, its corresponding code and its objective
value are:

\promptplaceholder{ALGORITHM\_1\_DESCRIPTION}

\promptplaceholder{ALGORITHM\_1\_CODE}

Objective value:
\promptplaceholder{ALGORITHM\_1\_OBJECTIVE\_VALUE}

\medskip

\centerline{\(\cdots\)}

\medskip

No.\promptplaceholder{NUMBER\_OF\_ALGORITHMS} algorithm's description,
its corresponding code and its objective value are:

\promptplaceholder{ALGORITHM\_K\_DESCRIPTION}

\promptplaceholder{ALGORITHM\_K\_CODE}

Objective value:
\promptplaceholder{ALGORITHM\_K\_OBJECTIVE\_VALUE}

\medskip

\textcolor{mctsactionred}{
Please help me create a new algorithm that is inspired by all the above
algorithms with its objective value lower than any of them.
}

\medskip

Firstly, list some ideas in the provided algorithms that are clearly
helpful to a better algorithm. Secondly, based on the listed ideas,
describe the design idea and main steps of your new algorithm in one
sentence. The description must be inside a brace. Thirdly, implement it
in Python as a function named
\textcolor{mctsfuncblue}{
`\promptplaceholder{FUNCTION\_NAME}'
}.

This function should accept
\textcolor{mctsinputorange}{
\promptplaceholder{NUMBER\_OF\_INPUTS}
}
input(s):
\textcolor{mctsinputorange}{
\promptplaceholder{FUNCTION\_INPUTS}
}.
The function should return
\textcolor{mctsinputorange}{
\promptplaceholder{NUMBER\_OF\_OUTPUTS}
}
output(s):
\textcolor{mctsinputorange}{
\promptplaceholder{FUNCTION\_OUTPUTS}
}.
\textcolor{mctstaskgreen}{
\promptplaceholder{INPUT\_OUTPUT\_INFORMATION}
}
\promptplaceholder{OTHER\_INFORMATION}

\medskip

Do not give additional explanations.
\end{mctsactionprompt}

\section{Task Descriptions and Seed Heuristics}
\label{app:task_descriptions_and_seeds}

This section provides the task descriptions inserted into the
task-specific prompt configurations and the seed heuristics used to
initialize the corresponding search spaces. Following
MCTS-AHD~{\citep{zheng2025mctsahd}}, each seed heuristic is a simple
task-specific scoring rule compatible with the fixed solver interface.
All compared LLM-based AHD methods use the same seed heuristic for each
task to control for differences caused by search initialization.

\subsection{CVRP-ACO}
\label{app:seed_cvrp}

\paragraph{Task description.}

We solve the Capacitated Vehicle Routing Problem through stochastic
solution sampling. The objective is to find a set of shortest routes that
visits all customer nodes and returns to the depot. Each customer has a
demand and each vehicle has a fixed capacity. The cumulative demand of
each route cannot exceed the vehicle capacity, and the vehicle returns to
the depot before serving additional customers when necessary.

\paragraph{Seed heuristic.}

The initial heuristic assigns higher desirability to transitions with
shorter distances:

\begin{lstlisting}[style=seedpython]
import numpy as np

def heuristics_v1(distance_matrix, coordinates, demands, capacity):
    return 1 / distance_matrix
\end{lstlisting}

\subsection{OP-ACO}
\label{app:seed_op}

\paragraph{Task description.}

We solve the Orienteering Problem through stochastic solution sampling.
Starting from the depot, the objective is to visit a subset of
prize-bearing nodes and return to the depot within a prescribed maximum
travel length, while maximizing the total collected prize.

\paragraph{Seed heuristic.}

The initial heuristic prioritizes destination nodes with larger prizes
and shorter transition distances:

\begin{lstlisting}[style=seedpython]
import numpy as np

def heuristics_v1(prize, distance, maxlen):
    return prize[np.newaxis, :] / distance
\end{lstlisting}

\subsection{MKP-ACO}
\label{app:seed_mkp}

\paragraph{Task description.}

We solve the Multiple Knapsack Problem through stochastic solution
sampling guided by the generated heuristic. The objective is to select
a subset of items that maximizes the total prize while satisfying the
maximum-weight constraint in every resource dimension.

\paragraph{Seed heuristic.}

The initial heuristic scores each item according to its prize divided by
its total resource consumption across all dimensions:

\begin{lstlisting}[style=seedpython]
import numpy as np

def heuristics_v1(prize, weight):
    return prize / np.sum(weight, axis=1)
\end{lstlisting}

\subsection{TSP-GLS}
\label{app:seed_tsp}

\paragraph{Task description.}

We solve the Traveling Salesman Problem using Guided Local Search. The
objective is to find the shortest tour that visits every node exactly
once and returns to the starting node.

\paragraph{Seed heuristic.}

The initial knowledge matrix is directly given by the pairwise distance
matrix:

\begin{lstlisting}[style=seedpython]
import numpy as np

def heuristics_v1(distance_matrix):
    return distance_matrix
\end{lstlisting}

\lstdefinestyle{bestheuristic}{
    language=Python,
    basicstyle=\ttfamily\scriptsize,
    numbers=left,
    numberstyle=\tiny\color{black!65},
    numbersep=8pt,
    frame=single,
    rulecolor=\color{black!35},
    backgroundcolor=\color{black!2},
    columns=fullflexible,
    keepspaces=true,
    showstringspaces=false,
    breaklines=true,
    breakatwhitespace=false,
    tabsize=4,
    xleftmargin=14pt,
    framexleftmargin=12pt,
    xrightmargin=2pt,
    aboveskip=6pt,
    belowskip=10pt,
    captionpos=t
}

\section{Best Discovered Heuristics}
\label{app:best_discovered_heuristics}

Following prior AHD studies that report the implementations of discovered
heuristics~{\citep{zheng2025mctsahd,huang2025calm}}, this section presents
the best-performing heuristic obtained by our method for each optimization
task. Each listing contains the complete task-specific scoring function
used by the corresponding fixed solver.

\subsection{CVRP-ACO}
\label{app:best_cvrp}

The best heuristic discovered for CVRP-ACO generates an edge-desirability
matrix by jointly considering transition distance, customer demands,
capacity-related compatibility, geometric proximity, and angular
information.

\begin{lstlisting}[
    style=seedpython,
    caption={Best heuristic discovered for CVRP-ACO.},
    label={lst:best_cvrp_aco}
]
import numpy as np

def heuristics_v2(distance_matrix, coordinates, demands, capacity):
    n = len(demands)
    heuristic_matrix = np.zeros((n, n))

    for i in range(n):
        for j in range(n):
            if i != j:
                euclidean_distance = np.linalg.norm(coordinates[i] - coordinates[j])
                distance_ratio = 1.0 / (euclidean_distance ** 4 + 1e-9)
                demand_compatibility = np.sqrt(demands[i] * demands[j]) / (distance_matrix[i][j] ** 8 + 1e-9)
                load_penalty = max(demands[i] - demands[j], 0) / capacity
                proximity = 1.0 / (1 + euclidean_distance)
                depot_distance = np.linalg.norm(coordinates[0] - coordinates[i]) / (1 + np.linalg.norm(coordinates[0]))

                demand_variance = np.var(demands)
                demand_balance_factor = np.sqrt(demands[j] / demand_variance)

                route_balance = np.sqrt(i * j / n)
                balance_factor = 0.8

                depot_to_i = coordinates[i] - coordinates[0]
                edge_vector = coordinates[j] - coordinates[i]
                angle = np.arccos(np.dot(depot_to_i, edge_vector) / (np.linalg.norm(depot_to_i) * np.linalg.norm(edge_vector))) / np.pi
                angle_penalty = np.exp(-angle * 15)

                std_compatibility = (demands[i] + demands[j]) / (2 * demand_variance)
                distance_compatibility = 1 / (distance_matrix[i][j] ** 5 + 1e-9)
                load_balance_penalty = np.sqrt(demands[i] / (demand_variance * demands[j])) * load_penalty

                heuristic_value = (distance_ratio * demand_compatibility * proximity * std_compatibility * distance_compatibility * (1 - load_balance_penalty + 0.6 * demand_balance_factor * route_balance)) * (1 - balance_factor * load_balance_penalty) * angle_penalty
                heuristic_matrix[i][j] = heuristic_value

    return heuristic_matrix
\end{lstlisting}

\subsection{OP-ACO}
\label{app:best_op}

The best heuristic discovered for OP-ACO assigns transition desirability
according to node prize, the remaining travel budget, transition distance,
and proximity to the depot.

\begin{lstlisting}[
    style=seedpython,
    caption={Best heuristic discovered for OP-ACO.},
    label={lst:best_op_aco}
]
import numpy as np

def heuristics_v2(prize, distance, maxlen):
    n = len(prize)
    heuristics_matrix = np.zeros((n, n))
    for i in range(1, n):
        for j in range(1, n):
            if distance[0][j] <= maxlen:
                distance_to_depot = distance[0][j]
                remaining_distance = maxlen - distance_to_depot
                if remaining_distance > 0:
                    # Adjusted quartic and cubic penalties
                    distance_penalty = (distance[i][j] / (maxlen * distance_to_depot)) ** 4.2
                    travel_time_penalty = (distance[i][j] / (maxlen * distance_to_depot)) ** 3.4
                    # Weighted benefit score
                    benefit_score = (prize[j] * distance_to_depot * remaining_distance) / (distance_penalty * travel_time_penalty)
                    # Node importance with a quadratic threshold
                    node_importance = np.exp(-distance[i][j]**2 / (maxlen * 0.18))  # Quadratic decay
                    heuristics_matrix[i][j] = benefit_score * node_importance  # Integrated score
    return heuristics_matrix

\end{lstlisting}

\subsection{MKP-ACO}
\label{app:best_mkp}

The best heuristic discovered for MKP-ACO combines prize-to-consumption
ratios with the magnitude, dispersion, similarity, and density of the
multi-dimensional resource-consumption vectors.

\begin{lstlisting}[
    style=seedpython,
    caption={Best heuristic discovered for MKP-ACO.},
    label={lst:best_mkp_aco}
]
import numpy as np


def heuristics_v2(prize, weight):
    n, m = weight.shape
    norm_weights = np.linalg.norm(weight, axis=1)
    total_weight = weight.sum(axis=1)

    # Incorporate prize-to-weight ratio normalization
    normalized_ratio = prize / (np.linalg.norm(weight, ord=2, axis=1) + 1e-6) * prize / (np.std(weight, axis=1) + 1e-6)

    # Introduce a new dimension for the squared sum of weights
    squared_sum = np.sum((weight - total_weight[:, None] / m)**2, axis=1)

    # Adjust the heuristic score based on item-to-item similarity
    item_similarity = 1 - np.abs(weight[:, :, None] - weight[:, None, :]).mean(axis=1).mean(axis=1)
    similarity_factor = 1 / (1 + np.exp(-item_similarity * 10))

    # Introduce a penalty term to ensure weights don't cluster too tightly
    density_penalty = 1 / (1 + np.sqrt(np.sum(weight**2, axis=1)**2))

    heuristics_matrix = (prize / norm_weights) * normalized_ratio / np.log(norm_weights + 1) * (1 + total_weight + squared_sum) * similarity_factor * density_penalty
    return heuristics_matrix
\end{lstlisting}

\subsection{TSP-GLS}
\label{app:best_tsp}

The best heuristic discovered for TSP-GLS constructs an edge-level
knowledge matrix using normalized pairwise distances together with
node-level average-distance and distance-variance information.

\begin{lstlisting}[
    style=seedpython,
    caption={Best heuristic discovered for TSP-GLS.},
    label={lst:best_tsp_gls}
]
import numpy as np

def heuristics(distance_matrix):
    # Calculate the average distance to all other nodes for the reciprocal of the geometric mean
    average_distances = distance_matrix.sum(axis=0) / (distance_matrix.shape[0] - 1)
    reciprocal_geometric_mean = 1 / (average_distances ** 0.5)

    # Calculate the standard deviation of normalized distances to adjust edge importance
    mean_distances = distance_matrix.sum(axis=1) / distance_matrix.shape[0]
    variances = (distance_matrix - mean_distances[:, None]) ** 2
    variance_mean = variances.mean(axis=1)
    variance_std = variances.std(axis=1)
    variance_adjustment = variance_std + 1  # Adding 1 to avoid division by zero

    # Apply weighting factor considering the reciprocal of the geometric mean of distances and variance adjustment
    weighting_factor = reciprocal_geometric_mean * variance_adjustment[:, None]

    # Combine normalized distances and weighting factor
    heuristics_matrix = distance_matrix / distance_matrix.sum(axis=1)[:, None] * weighting_factor

    return heuristics_matrix
\end{lstlisting}

{
\section{Additional Experiments}
\label{app:arxiv_experiments}
\setcounter{table}{0}
\setcounter{figure}{0}
\renewcommand{\thefigure}{\thesection.\arabic{figure}}
\subsection{Independent Searches at the Largest Test Scales}

We compare CALM, MCTS+DPO and MCTS-EPPL at the largest test scale of each task. MCTS-EPPL uses $1{:}2{:}2{:}1$ and $k_{\mathrm{save}}=2$ throughout this comparison. MCTS+DPO retains on-policy pairs but omits EPS feedback and tree-augmented completion.

Each run returns the heuristic with the best objective on the search evaluation set. We then score that heuristic on the 64 test instances at the specified scale (Appendix~\ref{app:evaluation_protocols}). Each observation is the resulting test objective for one search. For TSP we report the objective itself, whereas Table~\ref{tab:tsp_gls_results} reports the gap to the optimum.

\begin{table}[H]
\centering\small\setlength{\tabcolsep}{3pt}
\caption{Comparison of CALM, MCTS+DPO, and MCTS-EPPL at the largest evaluated scale of each task. Entries show the mean $\pm$ sample SD over ten independent runs. Bold marks the best mean in each row. Arrows indicate the preferred direction. MKP uses $k_{\mathrm{save}}=2$.}
\label{tab:rebuttal_repeats}
\begin{tabular}{lccc}
\toprule Task & CALM & MCTS+DPO & MCTS-EPPL \\
\midrule
OP ($N=200$) $\uparrow$ & $51.66746\pm3.59137$ & $55.27941\pm0.57495$ & $\mathbf{55.60161\pm0.87145}$ \\
CVRP ($N=200$) $\downarrow$ & $28.57729\pm1.08823$ & $28.11797\pm1.03423$ & $\mathbf{27.39406\pm0.60676}$ \\
MKP ($N=500$) $\uparrow$ & $100.97564\pm2.63189$ & $101.91803\pm0.34840$ & $\mathbf{103.15732\pm0.52166}$ \\
TSP ($N=500$) $\downarrow$ & $16.66272\pm0.00343$ & $16.67911\pm0.03110$ & $\mathbf{16.65528\pm0.00696}$ \\
\bottomrule
\end{tabular}
\end{table}
The ten-run results in Table~\ref{tab:rebuttal_repeats} quantify variation across searches. The main comparisons in Tables~\ref{tab:aco_results} and~\ref{tab:tsp_gls_results} average three searches, and the OP ablations in Table~\ref{tab:op_aco_ablations} use five.

\begin{figure}[H]
\centering
\includegraphics[width=\linewidth]{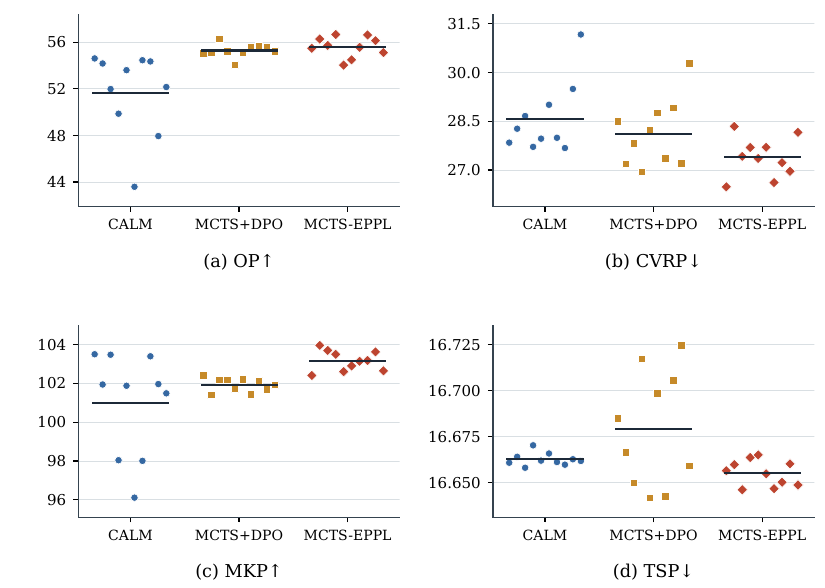}
\caption{Test objectives for ten searches per method. Horizontal bars mark means. Horizontal jitter separates observations. Arrows indicate the preferred direction.}
\label{fig:extra-runs}
\end{figure}
\clearpage

\paragraph{Variation across searches.}
MCTS-EPPL has the best mean on all four tasks (Figure~\ref{fig:extra-runs}). Two CALM runs on OP fall below 48. All ten MCTS-EPPL runs exceed 54, with a minimum of 54.03308. MCTS+DPO has lower sample SD on OP and MKP, and CALM has lower SD on TSP.

\paragraph{Statistical comparisons.}
We compare MCTS-EPPL with each baseline using a one-sided Welch test on the ten run-level objectives per method. The alternative is a higher mean for OP and MKP and a lower mean for CVRP and TSP. The tests allow unequal variances. Table~\ref{tab:pvalues_extra} gives individual $p$-values without a multiple-comparison adjustment.

\begin{table}[H]
\centering\small
\caption{One-sided Welch tests comparing MCTS-EPPL with CALM and MCTS+DPO, using ten independent runs per method.}
\label{tab:pvalues_extra}
\begin{tabular}{lcc}
\toprule Task & vs. CALM & vs. MCTS+DPO \\
\midrule OP & 0.003555 & 0.172006 \\
CVRP & 0.004715 & 0.038090 \\
MKP & 0.014224 & 0.000006 \\
TSP & 0.004734 & 0.019921 \\
\bottomrule
\end{tabular}
\end{table}
At the individual $0.05$ threshold, all four comparisons with CALM and three with MCTS+DPO favor MCTS-EPPL. For OP, the mean exceeds that of MCTS+DPO by $0.322$, but the test does not reach this threshold ($p=0.172006$).

{\setlength{\intextsep}{5pt}\setlength{\abovecaptionskip}{3pt}
\paragraph{Individual test objectives.}
Tables~\ref{tab:r1}--\ref{tab:r4} give the values plotted in Figure~\ref{fig:extra-runs}. Within each method the first row lists observations 1--5 and the second lists observations 6--10. Column positions do not identify matched seeds or a time sequence.
\begin{table}[H]
\centering\footnotesize\setlength{\tabcolsep}{5pt}
\caption{OP test objectives at $N=200$.}\label{tab:r1}
\begin{tabular}{llrrrrr}
\toprule Method & Runs & 1 & 2 & 3 & 4 & 5 \\
\midrule
CALM & 1--5 & 54.44772 & 54.59988 & 53.59441 & 54.34182 & 52.15021 \\
 & 6--10 & 43.59363 & 47.94428 & 49.86107 & 51.97452 & 54.16704 \\
MCTS+DPO & 1--5 & 55.54411 & 56.28461 & 54.04452 & 55.60247 & 55.05448 \\
 & 6--10 & 55.21720 & 55.08231 & 55.20359 & 55.11035 & 55.65047 \\
MCTS-EPPL & 1--5 & 54.48506 & 56.65320 & 56.26052 & 56.12718 & 55.55019 \\
 & 6--10 & 55.71733 & 55.46979 & 56.61646 & 54.03308 & 55.10329 \\
\bottomrule
\end{tabular}
\end{table}
\begin{table}[H]
\centering\footnotesize\setlength{\tabcolsep}{5pt}
\caption{CVRP test objectives at $N=200$.}\label{tab:r2}
\begin{tabular}{llrrrrr}
\toprule Method & Runs & 1 & 2 & 3 & 4 & 5 \\
\midrule
CALM & 1--5 & 27.84025 & 27.96224 & 31.16661 & 27.71116 & 28.26850 \\
 & 6--10 & 27.99002 & 29.00602 & 29.49254 & 27.67542 & 28.66012 \\
MCTS+DPO & 1--5 & 28.91798 & 27.82624 & 30.28263 & 28.48927 & 27.21138 \\
 & 6--10 & 28.21809 & 27.18898 & 28.75395 & 27.35479 & 26.93643 \\
MCTS-EPPL & 1--5 & 27.41849 & 26.96157 & 27.22394 & 26.61337 & 28.33860 \\
 & 6--10 & 27.35456 & 28.15754 & 27.69906 & 27.69041 & 26.48306 \\
\bottomrule
\end{tabular}
\end{table}
\begin{table}[H]
\centering\footnotesize\setlength{\tabcolsep}{5pt}
\caption{MKP test objectives at $N=500$.}\label{tab:r3}
\begin{tabular}{llrrrrr}
\toprule Method & Runs & 1 & 2 & 3 & 4 & 5 \\
\midrule
CALM & 1--5 & 101.48182 & 101.95821 & 103.38716 & 101.93507 & 96.11593 \\
 & 6--10 & 98.00681 & 101.87057 & 98.04127 & 103.46718 & 103.49236 \\
MCTS+DPO & 1--5 & 101.70050 & 102.19832 & 101.90743 & 102.17386 & 101.67529 \\
 & 6--10 & 102.40078 & 101.43281 & 101.40105 & 102.18469 & 102.10561 \\
MCTS-EPPL & 1--5 & 102.63846 & 103.94934 & 103.61348 & 102.89243 & 103.68929 \\
 & 6--10 & 102.60040 & 102.40153 & 103.48742 & 103.17233 & 103.12852 \\
\bottomrule
\end{tabular}
\end{table}
\begin{table}[H]
\centering\footnotesize\setlength{\tabcolsep}{5pt}
\caption{TSP test objectives at $N=500$.}\label{tab:r4}
\begin{tabular}{llrrrrr}
\toprule Method & Runs & 1 & 2 & 3 & 4 & 5 \\
\midrule
CALM & 1--5 & 16.66185 & 16.66090 & 16.66412 & 16.65818 & 16.67034 \\
 & 6--10 & 16.66279 & 16.66203 & 16.66591 & 16.66127 & 16.65984 \\
MCTS+DPO & 1--5 & 16.65013 & 16.65918 & 16.64273 & 16.69837 & 16.64199 \\
 & 6--10 & 16.72449 & 16.66666 & 16.68491 & 16.71723 & 16.70542 \\
MCTS-EPPL & 1--5 & 16.65657 & 16.65037 & 16.66028 & 16.66375 & 16.64623 \\
 & 6--10 & 16.65491 & 16.65987 & 16.64682 & 16.66513 & 16.64885 \\
\bottomrule
\end{tabular}
\end{table}

}
\subsection{Search Feedback and Budget Controls}

\paragraph{Does the choice of feedback signal matter?}
We compare EPS with the backpropagated $Q$ value as the search-feedback signal under the same $1{:}2{:}2{:}1$ operator weights. EPS increases the mean OP objective by 0.44142 (0.80\%) and reduces mean CVRP cost by 0.42199 (1.52\%) (Table~\ref{tab:main_eps_q}).

\begin{table}[H]
\centering\small

\caption{Comparison of EPS and $Q$ as search-feedback preference signals on OP and CVRP at $N=200$. Entries report means $\pm$ sample SD. Arrows indicate the preferred direction.}
\label{tab:main_eps_q}
\begin{tabular}{lcc}\toprule Task & EPS & $Q$ \\
\midrule OP ($N=200$) $\uparrow$ & $\mathbf{55.60161\pm0.87145}$ & $55.16019\pm0.74938$ \\
CVRP ($N=200$) $\downarrow$ & $\mathbf{27.39406\pm0.60676}$ & $27.81605\pm0.63446$ \\
\bottomrule\end{tabular}\end{table}

\paragraph{How much preference data is needed?}
For each task we computed the mean number of preference pairs generated by MCTS+DPO. We stopped MCTS-EPPL after its cumulative pair count first exceeded this threshold. An expansion can add multiple pairs, so the final count can exceed the threshold.

\begin{table}[H]
\centering\small\setlength{\tabcolsep}{4pt}

\caption{Comparison with MCTS+DPO at comparable preference-pair counts on OP and CVRP. MCTS-EPPL stops after exceeding the baseline mean pair count; evaluations are averaged across runs and objectives are reported as mean $\pm$ standard deviation. Arrows indicate the preferred direction.}
\label{tab:main_pair_control}
\begin{tabular}{lrrrr}\toprule Task & Pair threshold & Evaluations & MCTS+DPO & MCTS-EPPL \\
\midrule OP $\uparrow$ & 534.4 & 694.4 & $55.27941\pm0.57495$ & $\mathbf{55.5418\pm0.55059}$ \\
CVRP $\downarrow$ & 550 & 729.8 & $28.11797\pm1.03423$ & $\mathbf{27.8870\pm0.92602}$ \\
\bottomrule\end{tabular}\end{table}

Compared with MCTS+DPO, MCTS-EPPL raised the mean OP objective by 0.26239 (0.47\%) and lowered mean CVRP cost by 0.23097 (0.82\%) after 694.4 and 729.8 evaluations on average, respectively. Generation and training times could vary.

\paragraph{Continuing from the same search state.}
We saved the tree and LoRA weights near 250, 500 and 750 evaluations in five MCTS+DPO searches per task on OP and CVRP. From each checkpoint we either continued MCTS+DPO or switched to MCTS-EPPL for approximately 250 more evaluations. We selected each branch's heuristic by its search objective and evaluated it on 64 test instances at $N=200$.

Switching to MCTS-EPPL yielded the better test objective in 27 of 30 comparisons. Sharing the starting state reduces the influence of early search differences.

\clearpage
\subsection{Search Convergence of MCTS-EPPL and MCTS+DPO}
\label{sec:paired-search-convergence}

Figure~\ref{fig:paired-dpo-eppl-convergence} compares MCTS-EPPL with MCTS+DPO across four tasks. MCTS+DPO retains on-policy preference pairs but omits both EPS-based search-feedback pairs and tree-augmented completion pairs. The curves therefore show the joint contribution of these two components.

At 1{,}000 evaluations, MCTS-EPPL leads on all four tasks, with a 1.97\% lower mean CVRP cost (8.9129 vs.\ 9.0924).

\begin{figure}[H]
  \centering
  \includegraphics[width=\linewidth]{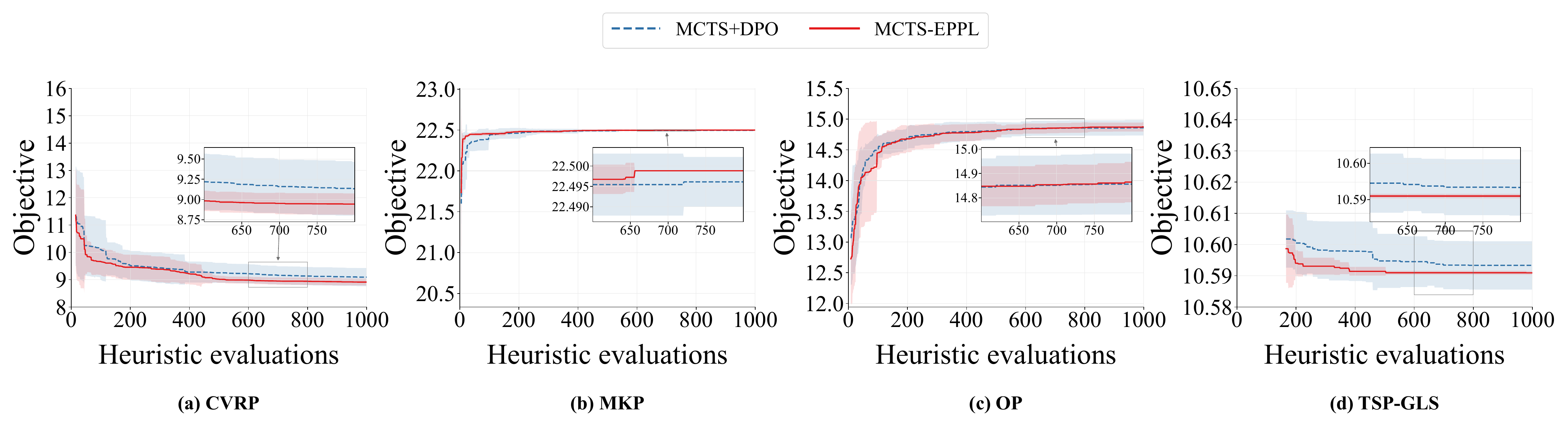}
  \caption{Convergence curves over heuristic evaluations for (a) CVRP, (b) MKP, (c) OP, and (d) TSP-GLS. Shaded bands show standard deviations, and insets highlight the late-evaluation region. Higher objectives are better for MKP and OP; lower objectives are better for CVRP and TSP-GLS.}
  \label{fig:paired-dpo-eppl-convergence}
\end{figure}

\subsection{Update Frequency and Completion Pairs}

\paragraph{Update frequency.}
We varied the number $K$ of node expansions between DPO updates on CVRP. For each setting we averaged search time and test cost over ten runs. The horizontal axis in Figure~\ref{fig:extra-updates}(a) gives the percentage reduction in mean time relative to updating after every expansion.

\begin{figure}[H]
\centering
\includegraphics[width=\linewidth]{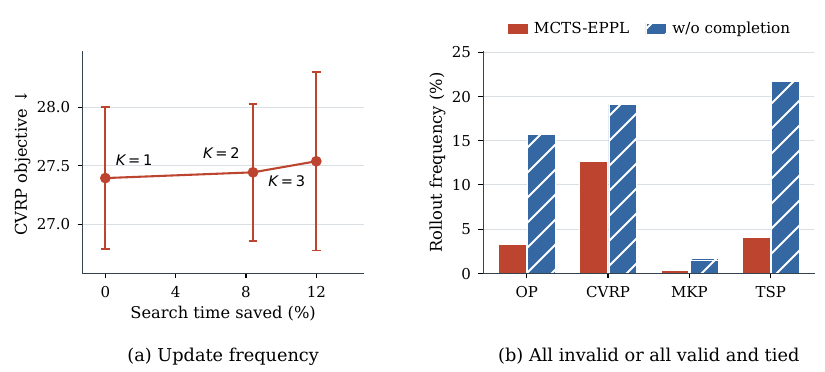}
\caption{(a) CVRP cost versus time saved. Error bars show one sample standard deviation. (b) Mean fraction of four-candidate rollouts with all candidates invalid or all valid and tied. Each setting uses ten runs.}
\label{fig:extra-updates}
\end{figure}

Figure~\ref{fig:extra-updates}(a) shows the lowest mean CVRP cost at $K=1$. Compared with updating after every expansion, updating every two or three expansions reduced mean search time by 8.4\% and 12.0\%, respectively, and increased mean cost by 0.18\% and 0.52\%.

\paragraph{Rollouts without a strict comparison.}
For each run we counted four-candidate rollouts in which either all candidates were invalid or all four were valid and had identical objectives after rounding to five decimal places. We divided this count by the number of four-candidate rollouts and averaged the proportions across runs.

Removing tree-augmented completion increased this fraction on all four tasks (Figure~\ref{fig:extra-updates}(b)). The largest change occurred on TSP, from 4.08\% to 21.73\%. The latter estimate varied considerably across runs (SD 18.84 percentage points).

\paragraph{Completion pairs with lower immediate quality.}
At $N=200$, the full method achieved $55.60161\pm0.87145$ on OP. Removing only completion pairs whose preferred heuristic had a worse immediate objective yielded $55.50716\pm0.77357$. The full method achieved a 0.17\% higher mean with a slightly larger sample standard deviation.

\subsection{Computational Cost and Candidate Validity}
\label{sec:extra-workload}
\label{app:computational_cost}

Table~\ref{tab:computational_cost} compares search time and additional GPU memory for the three fine-tuned methods on the same hardware.

\begin{table}[H]
    \centering
    \small
    \setlength{\tabcolsep}{6pt}
    \renewcommand{\arraystretch}{1.05}
    \caption{Computational cost under the common 1,000-heuristic-evaluation budget. Search time is the mean wall-clock time per run across CVRP-ACO, OP-ACO, TSP-GLS, and MKP-ACO. Fine-tuning GPU memory is the incremental usage of all method-owned processes relative to that method's inference-only baseline, reported as the mean and peak during fine-tuning. All methods use the same 24-GB RTX 4090 hardware.}
    \label{tab:computational_cost}
    \begin{tabular}{lccc}
        \toprule
        Method & Search time (h)$\downarrow$ & \shortstack{Mean memory\\increase (GB)} & \shortstack{Peak memory\\increase (GB)} \\
        \midrule
        CALM (local) & 1.44 & 2.1 & 2.5 \\
        EvoTune (budget-matched) & 13.25 & 3.9 & 6.2 \\
        MCTS-EPPL (ours) & 3.18 & 2.2 & 2.7 \\
        \bottomrule
    \end{tabular}
\end{table}

The evaluation budget counts heuristic evaluations. Two methods can reach that budget with different prompt lengths, completion lengths and numbers of auxiliary requests. Figure~\ref{fig:extra-tokens}(a) separates the input tokens used for main generation and description processing from the output tokens generated per run.

\begin{figure}[H]
\centering
\includegraphics[width=\linewidth]{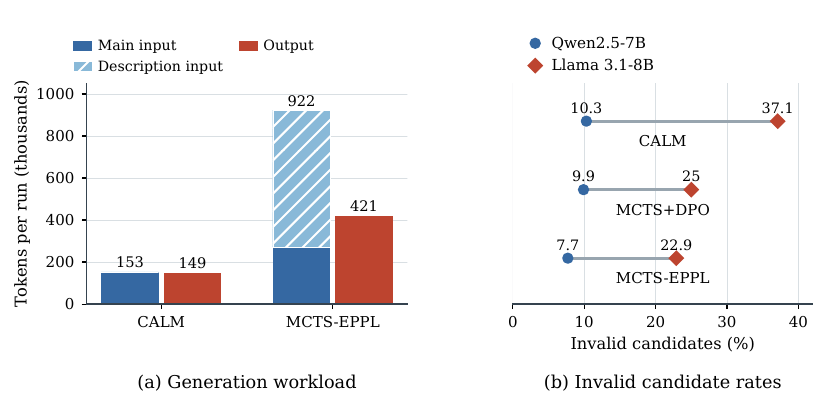}
\caption{(a) Recorded input and output tokens per run, in thousands. (b) Invalid candidates as a percentage of generated candidates for each method and INT4 backbone.}
\label{fig:extra-tokens}
\end{figure}

\paragraph{Token accounting.}
The main generation request averaged 1,098 input tokens for MCTS-EPPL and 610 for CALM. Description processing contributed about 70\% of MCTS-EPPL's generation-related input tokens. CALM had no separate description-processing entry. Completions averaged 354 and 149 tokens per candidate, respectively.

Candidate generation and DPO updates accounted for 46.7\% and 36.5\% of recorded MCTS-EPPL time. Together these stages occupied 83.2\% of the run.

\paragraph{Candidate validity.}
Figure~\ref{fig:extra-tokens}(b) counts invalid outputs among generated candidates. Recorded failures included syntax errors, missing code and missing target functions. All three methods had higher invalid rates with Llama than with Qwen. MCTS-EPPL had the lowest rate under each backbone.

\subsection{Backbone Comparison and Training Diagnostics}

\paragraph{Backbone comparison.}
We evaluated CALM, MCTS+DPO and MCTS-EPPL with Llama 3.1-8B-Instruct INT4 on OP and CVRP. Table~\ref{tab:llama_extra} shows that MCTS-EPPL retained its mean advantage over MCTS+DPO on both tasks, raising the mean OP objective by 2.16\% and lowering mean CVRP cost by 2.85\%.

\begin{table}[H]
\centering\small\setlength{\tabcolsep}{3pt}
\caption{Llama 3.1-8B-Instruct INT4 test objectives at $N=200$ (mean $\pm$ SD).}
\label{tab:llama_extra}
\begin{tabular}{lccc}
\toprule Task & CALM & MCTS+DPO & MCTS-EPPL \\
\midrule
OP ($N=200$) $\uparrow$ & $52.72902\pm2.95210$ & $54.43187\pm1.54590$ & $55.60828\pm0.49956$ \\
CVRP ($N=200$) $\downarrow$ & $29.29916\pm1.56523$ & $28.58208\pm2.05145$ & $27.76610\pm0.70142$ \\
\bottomrule
\end{tabular}
\end{table}

\paragraph{Training diagnostics.}

We examined candidate validity alongside gradient norms and DPO loss to check whether better test objectives coincided with changes in the optimization process. Table~\ref{tab:diagnostic_extra} summarizes the recorded norms before clipping, using the median for typical updates and the 99th percentile for large updates.

\begin{table}[H]
\centering\small\setlength{\tabcolsep}{4pt}
\caption{Candidate validity, pre-clipping gradient norms and DPO loss.}
\label{tab:diagnostic_extra}
\begin{tabular}{lccc}
\toprule Metric & MCTS-EPPL & MCTS+DPO & EvoTune \\
\midrule
Valid candidates & 92.3\% & 90.1\% & 45.65\% \\
Gradient norm: median / P99 & 4.90 / 18.13 & 6.59 / 25.42 & 313.35 / 938.18 \\
DPO loss: mean $\pm$ SD & $0.720\pm0.304$ & $0.745\pm0.251$ & $0.6931\pm0.0000$ \\
\bottomrule
\end{tabular}
\end{table}

MCTS-EPPL produced 2.2 percentage points more valid candidates than MCTS+DPO. Its median and upper-tail gradient norms were also lower.

\subsection{What Do Ranking Reversals Capture?}

The feedback comparison in Table~\ref{tab:main_eps_q} measures final test performance. To examine what a reversal means locally, we compared the ordering of two siblings with the ordering of their best first-layer descendants in five independent searches each on OP and CVRP.

\paragraph{Event selection.}
Whenever expanding sibling $A$ reversed the EPS order and generated a preference pair, we saved the tree, LoRA state and node scores. From this state we expanded sibling $B$ with the same operator and reference individual, requesting the same number of candidates. We ranked the two branches by the best search-set objective among their immediate descendants and restored the saved search state and continued the search.

\begin{table}[H]\centering\small
\caption{Mean reversal counts and ranking agreement per search on OP and CVRP.}
\label{tab:ranking_events_extra}
\begin{tabular}{lr}\toprule Measure & Average per run \\
\midrule Ranking-reversal events & 72 \\
Post-reversal EPS ordering agrees & 56/72 (77.8\%) \\
Immediate objective ordering agrees & 16/72 (22.2\%) \\
\bottomrule\end{tabular}\end{table}

\paragraph{Interpretation.}
After observing the expansion of sibling $A$, the updated EPS ranking agreed with the ordering of the best first-layer descendants in 77.8\% of the selected reversal events, compared with 22.2\% for the immediate objective (Table~\ref{tab:ranking_events_extra}).

\subsection{Operator Weights and Reference Policy}

\label{app:weight_reference}
\paragraph{Shared weights and comparison baselines.}
The common reference is $1{:}2{:}2{:}1$ in the order $e2,m1,m2,s1$, with $k_{\mathrm{save}}=2$. For a tested mean $m$ and the shared mean $m_0$, Figure~\ref{fig:extra-sensitivity}(a) reports $100(m-m_0)/|m_0|$ for maximization and the negative for minimization. Positive values indicate improvement.

\begin{figure}[H]
\centering
\includegraphics[width=\linewidth]{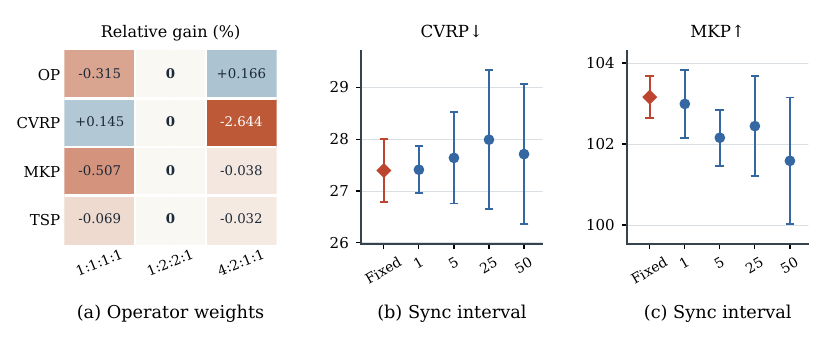}
\caption{(a) Gains relative to the shared default (bold zeros). The middle column shows the shared weights. Colors use a symmetric logarithmic scale. (b,c) Mean objectives with one standard deviation. Numeric intervals count DPO updates between reference synchronizations.}
\label{fig:extra-sensitivity}
\end{figure}

Relative to the shared weights, $4{:}2{:}1{:}1$ improves OP by 0.166\% but raises CVRP cost by 2.644\%. Uniform weights lower CVRP cost by 0.145\%. The shared setting gives the best mean on MKP and TSP.

\paragraph{Retained candidates.}
On MKP at $N=500$, the ten-run mean was $103.15732\pm0.52166$ for $k_{\mathrm{save}}=2$ and $102.91066\pm1.52750$ for $k_{\mathrm{save}}=4$. Retaining two candidates yielded a 0.24\% higher mean and a smaller sample standard deviation.

\paragraph{Reference policy.}
By default, we compute reference probabilities with the LoRA adapter disabled on the initial Qwen2.5-7B-Instruct model. Only the policy adapter receives updates. We compared this fixed reference with alternatives that synchronize the reference to the current policy after a specified number of DPO updates.

The fixed reference has the best mean on both tasks. Synchronizing every update comes closest, with 0.06\% higher mean CVRP cost and a 0.16\% lower mean MKP objective.

\clearpage
\subsection{Model Size and Search Time}

We compared CALM and MCTS-EPPL on CVRP using the 7B, 14B and 32B Qwen2.5-Instruct backbones with INT4 quantization. For each size we compared mean test costs within that backbone. We normalized mean search time by the corresponding 7B time to show the computational cost of increasing model size.

\begin{figure}[H]
\centering
\includegraphics[width=\linewidth]{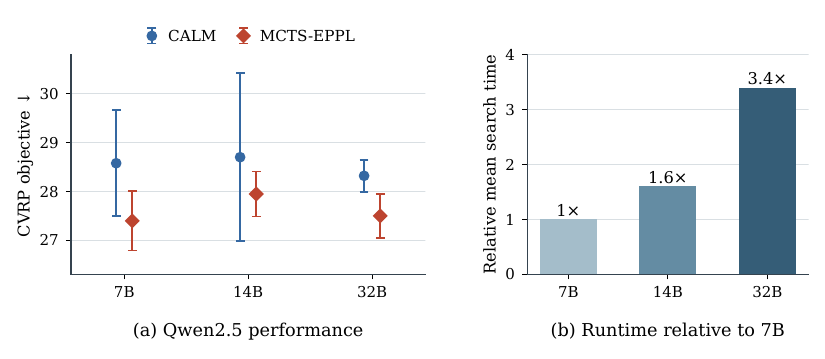}
\caption{(a) Mean CVRP cost with one standard deviation across runs. (b) Mean search time relative to the 7B backbone.}
\label{fig:extra-scale}
\end{figure}

MCTS-EPPL achieved a lower mean cost than CALM at every size (Figure~\ref{fig:extra-scale}). Both methods improved from 14B to 32B. For MCTS-EPPL the 32B mean still exceeded the 7B mean by 0.38\%, while mean search time reached $3.4\times$ the 7B time. The 7B model thus combined the lowest observed mean cost for MCTS-EPPL with the shortest search time in this comparison.
}

\section{MCTS-EPPL Pseudocode}
\label{app:pseudocode}
\setcounter{algorithm}{0}
\renewcommand{\thealgorithm}{\thesection.\arabic{algorithm}}

Algorithms~\ref{alg:mcts_eppl} and~\ref{alg:eps_preference} give an
implementation of MCTS-EPPL. In regular expansions, the shared weights in Section~\ref{subsec:experimental_setup} give sampling probabilities $(1/6,1/3,1/3,1/6)$ for $(e2,m1,m2,s1)$ by Eq.~\eqref{eq:operator_probability}. Initialization and progressive widening follow separate rules. Here,
$\mathrm{Ch}(v)$ denotes the children of $v$, $x_v$ is the prompt that
generated node $v$, $\mathsf{P}$ is the fixed prompt template, and
$\mathsf{R}$ denotes rank-biased sampling from a finite set.

\begin{algorithm}[!htbp]
\caption{MCTS-EPPL: selection, progressive widening, expansion, and MCTS backup.}
\label{alg:mcts_eppl}
\begin{algorithmic}[1]
\REQUIRE $\pi_\theta,\pi_{\mathrm{ref}},r,T,n,k_{\mathrm{save}},
\lambda_0,\alpha_{\mathrm{PW}},\alpha_{\mathrm{EPS}},
\beta_{\mathrm{EPS}},\mathcal{O}=\{e2,m1,m2,s1\},\{w_o\}_{o\in\mathcal{O}}$
\ENSURE $\pi_\theta,\mathcal{T}$
\STATE $(\mathcal{T},\mathcal{G}_0,\texttt{node\_set})\leftarrow(i1,e1)$;
$t\leftarrow|\mathcal{G}_0|$; $\mathcal{B}\leftarrow\varnothing$
\WHILE{$t<T$}
    \STATE $v\leftarrow r$
    \WHILE{$\mathrm{Ch}(v)\neq\varnothing\ \wedge\
    \lfloor N(v)^{\alpha_{\mathrm{PW}}}\rfloor<|\mathrm{Ch}(v)|$}
        \STATE $\lambda_t\leftarrow\lambda_0(T-t)/T$
        \STATE $v\leftarrow\displaystyle\arg\max_{c\in\mathrm{Ch}(v)}
        \left\{\frac{Q(c)-q_{\min}}{q_{\max}-q_{\min}}+
        \lambda_t\sqrt{\frac{\ln(N(v)+1)}{N(c)}}\right\}$
    \ENDWHILE
    \STATE $\mathcal{P}\leftarrow\mathrm{path}(r,v)$;
    $\mathcal{A}\leftarrow\mathcal{P}\setminus\{r\}$;
    $\mathcal{V}\leftarrow\bigcup_{a\in\mathcal{A}}
    \{z\in\mathcal{T}\setminus\{r\}:x_z=x_a\}$
    \STATE $\rho^-_{t-1}(z)\leftarrow1+\sum_{u\in\mathcal{V}}
    \mathbf{1}[x_u=x_z\ \wedge\ \operatorname{EPS}_{t-1}(u)<
    \operatorname{EPS}_{t-1}(z)]$, $\ \forall z\in\mathcal{V}$
    \IF{$\lfloor N(v)^{\alpha_{\mathrm{PW}}}\rfloor\geq|\mathrm{Ch}(v)|$}
        \STATE $(o,k)\leftarrow(e1,1)$ if $v=r$; otherwise $(o,k)\leftarrow(e2,1)$
    \ELSE
        \STATE $\Pr(o)=w_o/\sum_{o'\in\mathcal{O}}w_{o'}$, $\ o\in\mathcal{O}$;
        $k\leftarrow k_{\mathrm{save}}$
    \ENDIF
    \STATE $\xi\leftarrow\varnothing$; if $o=e2$, $\xi\leftarrow
    \mathsf{R}(\texttt{node\_set})$; $x\leftarrow\mathsf{P}(v,o,\xi)$
    \FOR{$i=1,\ldots,n$}
        \STATE $y_i\sim\pi_\theta(\cdot\mid x)$; $h_i\leftarrow y_i$;
        $c_i\leftarrow(v,\xi,o,x,h_i,f(h_i))$
    \ENDFOR
    \STATE $\mathcal{C}\leftarrow\{c_1,\ldots,c_n\}$;
    $\mathcal{C}_{\mathrm{val}}\leftarrow\{c\in\mathcal{C}:f(h_c)<+\infty\}$;
    $\mathcal{G}_t\leftarrow\mathcal{G}_{t-1}\cup\mathcal{C}_{\mathrm{val}}$
    \STATE $\mathcal{C}_{\mathrm{save}}\leftarrow\{c_{(j)}\}_{j=1}^{
    \min(k,|\mathcal{C}_{\mathrm{val}}|)}$, where
    $f(h_{c_{(1)}})\leq\cdots\leq f(h_{c_{(|\mathcal{C}_{\mathrm{val}}|)}})$
    \STATE $\mathcal{T}\leftarrow\mathcal{T}\cup
    \{(v,c):c\in\mathcal{C}_{\mathrm{save}}\}$;
    $\texttt{node\_set}\leftarrow\texttt{node\_set}\cup\mathcal{C}_{\mathrm{save}}$
    \FORALL{$c\in\mathcal{C}_{\mathrm{save}}$}
        \STATE $Q(c)\leftarrow g(h_c)$; $N(c)\leftarrow1$
    \ENDFOR
    \STATE $q_{\min}\leftarrow\min_{z\in\mathcal{T}\setminus\{r\}}Q(z)$;
    $q_{\max}\leftarrow\max_{z\in\mathcal{T}\setminus\{r\}}Q(z)$
    \FORALL{$a\in\mathcal{P}$, from $v$ to $r$}
        \STATE $Q(a)\leftarrow\max_{c\in\mathrm{Ch}(a)}Q(c)$;
        $N(a)\leftarrow\sum_{c\in\mathrm{Ch}(a)}N(c)$
    \ENDFOR
    \STATE $(\{\operatorname{EPS}_t(a)\}_{a\in\mathcal{A}},
    \mathcal{B}_{\mathrm{on}},\mathcal{B}_{\mathrm{sf}})\leftarrow
    \text{Algorithm~\ref{alg:eps_preference}}(\mathcal{A},\mathcal{V},
    \mathcal{G}_t,\mathcal{C},v,o,x,\xi,\texttt{node\_set},\rho^-_{t-1})$
    \STATE $\mathcal{B}\leftarrow\mathcal{B}\cup\mathcal{B}_{\mathrm{on}}
    \cup\mathcal{B}_{\mathrm{sf}}$; $t\leftarrow t+|\mathcal{C}|$
    \IF{$\mathcal{B}\neq\varnothing$}
        \STATE $\Delta_\theta(x,y)\leftarrow
        \log\frac{\pi_\theta(y\mid x)}{\pi_{\mathrm{ref}}(y\mid x)}$
        \STATE $\theta\leftarrow\displaystyle\arg\min_{\theta_{\mathrm{LoRA}}}
        \left\{-\frac{1}{|\mathcal{B}|}\sum_{(x,y^+,y^-)\in\mathcal{B}}
        \log\sigma\big(\beta[\Delta_\theta(x,y^+)-\Delta_\theta(x,y^-)]\big)\right\}$
        \STATE $\mathcal{B}\leftarrow\varnothing$
    \ENDIF
\ENDWHILE
\RETURN $\pi_\theta,\mathcal{T}$
\end{algorithmic}
\end{algorithm}

\begin{algorithm}[!htbp]
\caption{EPS recomputation and evolutionary-potential-aware preference construction.}
\label{alg:eps_preference}
\begin{algorithmic}[1]
\REQUIRE $\mathcal{A},\mathcal{V},\mathcal{G}_t,\mathcal{C},v,o,x,\xi,
\texttt{node\_set},\rho^-_{t-1},\alpha_{\mathrm{EPS}},\beta_{\mathrm{EPS}}$
\ENSURE $\{\operatorname{EPS}_t(a)\}_{a\in\mathcal{A}},
\mathcal{B}_{\mathrm{on}},\mathcal{B}_{\mathrm{sf}}$
\STATE $\mathcal{C}_{\mathrm{val}}\leftarrow
\{c\in\mathcal{C}:f(h_c)<+\infty\}$
\FORALL{$a\in\mathcal{A}$}
    \STATE $\mathcal{D}^{t}_{\ell}(a)\leftarrow
    \{u\in\mathcal{G}_t:\operatorname{dist}_{\mathrm{gen}}(a,u)=\ell,
    f(h_u)\neq f(h_{\mathrm{par}(u)}),
    [o_u\neq e2\ \vee\ f(h_u)\neq f(h_{\mathrm{ref}(u)})]\}$
    \IF{$\mathcal{D}^{t}_{\ell}(a)=\varnothing$ for every $\ell\geq1$}
        \STATE $\operatorname{EPS}_t(a)\leftarrow f(h_a)$
    \ELSE
        \STATE $D_t(a)\leftarrow\max\{\ell:\mathcal{D}^{t}_{\ell}(a)\neq\varnothing\}$
        \FOR{$\ell=1,\ldots,D_t(a)$}
            \STATE $S^{t}_{\ell}(a)\leftarrow\alpha_{\mathrm{EPS}}
            \min_{u\in\mathcal{D}^{t}_{\ell}(a)}f(h_u)+
            \frac{1-\alpha_{\mathrm{EPS}}}{|\mathcal{D}^{t}_{\ell}(a)|}
            \sum_{u\in\mathcal{D}^{t}_{\ell}(a)}f(h_u)$
        \ENDFOR
        \STATE $\operatorname{EPS}_t(a)\leftarrow
        \displaystyle\frac{\sum_{\ell=1}^{D_t(a)}
        \beta_{\mathrm{EPS}}^{\ell-1}S^{t}_{\ell}(a)}
        {\sum_{\ell=1}^{D_t(a)}\beta_{\mathrm{EPS}}^{\ell-1}}$
    \ENDIF
\ENDFOR
\STATE $\overline{\operatorname{EPS}}_t(z)\leftarrow
\operatorname{EPS}_t(z)$ if $z\in\mathcal{A}$; otherwise
$\overline{\operatorname{EPS}}_t(z)\leftarrow\operatorname{EPS}_{t-1}(z)$
\STATE $\rho^+_t(z)\leftarrow1+\sum_{u\in\mathcal{V}}
\mathbf{1}[x_u=x_z\ \wedge\ \overline{\operatorname{EPS}}_t(u)<
\overline{\operatorname{EPS}}_t(z)]$, $\ \forall z\in\mathcal{V}$
\STATE $(c_{[1]},\ldots,c_{[m]})\leftarrow
\operatorname{sort}(\mathcal{C}_{\mathrm{val}};f(h_c)\uparrow)$
\STATE $\mathcal{B}_{\mathrm{on}}\leftarrow
\{(x,h_{c_{[j]}},h_{c_{[j+1]}}):1\leq j<m,
f(h_{c_{[j]}})<f(h_{c_{[j+1]}})\}$
\STATE $\mathcal{C}_0\leftarrow\{c\in\mathcal{C}:c\notin\mathcal{C}_{\mathrm{val}}
\ \vee\ f(h_c)=f(h_v)\ \vee\ [o=e2\ \wedge\ f(h_c)=f(h_\xi)]
\ \vee\ \forall c'\in\mathcal{C}_{\mathrm{val}},f(h_{c'})=f(h_c)\}$
\FORALL{$c\in\mathcal{C}_0$}
    \STATE $\mathcal{E}(c)\leftarrow\{z\in\texttt{node\_set}:z\notin\{v,\xi,c\},
    h_z\neq h_c,\ f(h_z)\notin\{f(h_c),f(h_v)\}\}$
    \IF{$\{z\in\mathcal{E}(c):f(h_z)<f(h_c)\}\neq\varnothing$}
        \STATE $z^+\leftarrow\mathsf{R}(\{z\in\mathcal{E}(c):f(h_z)<f(h_c)\})$
    \ELSIF{$\mathcal{E}(c)\neq\varnothing$}
        \STATE $z^+\leftarrow\mathsf{R}(\mathcal{E}(c))$
    \ENDIF
    \STATE $\mathcal{B}_{\mathrm{on}}\leftarrow\mathcal{B}_{\mathrm{on}}
    \cup\{(x,h_{z^+},h_c)\}$ if $z^+$ exists
\ENDFOR
\STATE $\mathcal{B}_{\mathrm{sf}}\leftarrow
\{(x_{ab},h_a,h_b):a,b\in\mathcal{V},\ a\neq b,\ x_a=x_b,
[\rho^-_{t-1}(a)-\rho^-_{t-1}(b)]
[\rho^+_t(a)-\rho^+_t(b)]<0,
\overline{\operatorname{EPS}}_t(a)<\overline{\operatorname{EPS}}_t(b)\}$
\RETURN $\{\operatorname{EPS}_t(a)\}_{a\in\mathcal{A}},
\mathcal{B}_{\mathrm{on}},\mathcal{B}_{\mathrm{sf}}$
\end{algorithmic}
\end{algorithm}

\end{document}